\documentclass[letterpaper,10pt,conference]{ieeeconf}
\IEEEoverridecommandlockouts
\newif\ifsubmission
\submissionfalse
\newif\ifarxiv
\arxivtrue

\usepackage{cite}
\usepackage{amsmath,amssymb,amsfonts}
\usepackage{graphicx}
\usepackage{textcomp}
\usepackage{xcolor}
\usepackage{booktabs}
\usepackage{multirow}
\usepackage{array}
\usepackage{colortbl}
\usepackage{placeins}

\usepackage{graphicx}
\usepackage{xspace}
\usepackage{needspace}
\usepackage{cuted}      
\usepackage{multicol}   
\usepackage{balance}    
\usepackage{tikz}
\usetikzlibrary{arrows.meta,calc,fit,matrix,patterns,positioning}

\usepackage{capt-of}

\newlength{\paperFloatGap}
\newlength{\paperCaptionGap}
\makeatletter
\renewcommand{\@IEEEfigurecaptionsepspace}{\vskip\paperCaptionGap\relax}
\renewcommand{\@IEEEtablecaptionsepspace}{\vskip\paperCaptionGap\relax}
\let\paperOriginalMakeCaption\@makecaption
\long\def\@makecaption#1#2{%
  \ifx\@captype\@IEEEtablestring
    \par\noindent
    \parbox[t]{\linewidth}{\normalfont\footnotesize
      \noindent #1: #2\par}%
    \par\@IEEEtablecaptionsepspace
  \else
    \paperOriginalMakeCaption{#1}{#2}%
  \fi}

\makeatother

\makeatletter
\let\NAT@parse\@undefined
\makeatother

\ifsubmission
  \usepackage[hidelinks]{hyperref}
\else
  \usepackage[colorlinks,linkcolor=red,citecolor=blue,urlcolor=magenta]{hyperref}
\fi
\usepackage[capitalise,noabbrev]{cleveref}
\usepackage{etoc}
\AtBeginDocument{\etocdepthtag.toc{main}}

\makeatletter
\newcommand{\appendixparagraph}[1]{%
  \if@noskipsec
    \leavevmode\par\nobreak
  \else
    \par
  \fi
  \noindent\mbox{\textbf{#1.}}\enspace\ignorespaces}
\makeatother

\newcommand{\appendixcontentspage}{%
  \nobreak\hspace{0.5em}%
  \leaders\hbox to 0.55em{\hss\textcolor{black!30}{.}\hss}\hfill
  \nobreak\hspace{0.5em}%
  \makebox[1.5em][r]{\hypersetup{linkcolor=modelTitleBlue}\etocpage}}

\newcommand{\appendixcontents}{%
      \begingroup
      \pdfbookmark[1]{Appendix Contents}{appendix-contents}%
      \hypersetup{linkcolor=black!85,linktoc=all}%
      \fontsize{9}{11}\selectfont
      \setlength{\parindent}{0pt}%
      \setlength{\parskip}{0pt}%
      \etocsettagdepth{main}{none}%
      \etocsettagdepth{appendix}{subsubsection}%
      \etocsetnexttocdepth{subsubsection}%
      \etocsetstyle{section}{}{}
        {\par\addvspace{6pt}\noindent
         {\hypersetup{linkcolor=modelTitleBlue}\bfseries
          \etocname\nobreak\hfill\makebox[1.5em][r]{\etocpage}}%
         \par\nopagebreak[4]}{}
      \etocsetstyle{subsection}{}{}
        {\par\noindent\hangindent=3.5em
         \hspace*{0.7em}\makebox[2.8em][l]{\etocnumber}%
         \etocname\appendixcontentspage\par}{}
      \etocsetstyle{subsubsection}{}{}
        {\par\noindent\hangindent=5.1em
         \hspace*{1.4em}\makebox[3.7em][l]{\etocnumber}%
         \etocname\appendixcontentspage\par}{}
      \etocsettocstyle
        {\noindent{\normalsize\bfseries\color{modelTitleBlue}Appendix Contents}%
         \hfill{\fontsize{8}{10}\selectfont\color{black!55}Page}\par
         \vspace{3pt}{\color{modelTitleBlue!35}\hrule height 0.4pt}%
         \vspace{4pt}}
        {\par}%
      \tableofcontents
      \endgroup
}

\newcommand{\modelnamestring}{WE-Dream}
\newcommand{\modelname}{\mbox{\modelnamestring}\xspace}
\newcommand{\dataname}{\mbox{EgoWE}\xspace}

\newcommand{\papertitlefont}{\LARGE\bfseries}
\ifsubmission\else
  \ifarxiv
    \renewcommand{\papertitlefont}{\fontsize{18}{22}\selectfont\bfseries}
  \fi
\fi

\definecolor{modelTitleBlue}{HTML}{6486BD}
\definecolor{modelTitlePurple}{HTML}{8B80BB}
\definecolor{modelTitleRose}{HTML}{BF87A7}
\ExplSyntaxOn
\cs_new_protected:Npn \paper_gradient_model_name:
  {
    \group_begin:
    \str_set:Nx \l_tmpa_str { \modelnamestring }
    \mbox{
      \int_step_inline:nn { \str_count:N \l_tmpa_str }
        {
          \int_compare:nNnTF {##1} < {4}
            {
              \textcolor
                {modelTitleBlue!\int_eval:n {100 * (3 - ##1) / 2}!modelTitlePurple}
                {\str_item:Nn \l_tmpa_str {##1}}
            }
            {
              \textcolor
                {modelTitlePurple!\int_eval:n
                  {100 * (\str_count:N \l_tmpa_str - ##1) /
                    \int_max:nn {1} {\str_count:N \l_tmpa_str - 4}}
                  !modelTitleRose}
                {\str_item:Nn \l_tmpa_str {##1}}
            }
        }
    }
    \group_end:
  }
\NewDocumentCommand{\modeltitle}{}
  {
    \ifsubmission
      \modelname
    \else
      \ifarxiv
        \texorpdfstring{\paper_gradient_model_name:}{\modelnamestring}\xspace
      \else
        \modelname
      \fi
    \fi
  }
\ExplSyntaxOff

\newcommand{\jointmode}{\textit{joint}\xspace}
\newcommand{\actiononly}{\textit{action-only}\xspace}

\newcommand{\todo}[1]{{\color{red}#1}}
\newcommand{\TODO}[1]{\textbf{\color{red}[TODO: #1]}}

\newcommand{\DISCUSS}[1]{#1}
\expandafter\newcommand\csname wd_discuss\endcsname[1]{{\color{blue}#1}}
\newcommand{\wdDiscuss}[1]{\csname wd_discuss\endcsname{#1}}
\definecolor{GammaColor}{rgb}{0.514,0.34,0.224}
\newcommand{\weiduo}[1]{{\color{GammaColor}Weiduo: #1}}

\ifsubmission
  \renewcommand{\todo}[1]{}
  \renewcommand{\TODO}[1]{}
  
  \renewcommand{\DISCUSS}[1]{#1}
  \expandafter\renewcommand\csname wd_discuss\endcsname[1]{#1}
  \renewcommand{\weiduo}[1]{}
\fi

\definecolor{paperTableHeader}{HTML}{EBEBEB}
\definecolor{paperTableSR}{HTML}{DDE8F7}
\definecolor{paperTableProgress}{HTML}{F8EBDD}
\definecolor{paperTableSRInk}{HTML}{365F94}
\definecolor{paperTableProgressInk}{HTML}{8A5A2B}
\definecolor{paperTableHighlight}{HTML}{F2F5F8}
\definecolor{paperTableRule}{HTML}{D4DCE4}
\newcommand{\paperTableStyle}{%
  \small
  \setlength{\tabcolsep}{4pt}%
  \renewcommand{\arraystretch}{1.18}%
  \setlength{\heavyrulewidth}{0.6pt}%
  \setlength{\lightrulewidth}{0.35pt}%
  \arrayrulecolor{paperTableRule}%
}
\newcommand{\paperTableReset}{\arrayrulecolor{black}}

\makeatletter
\newcommand{\paperFloatContent}[2]{%
  \begingroup
  \renewenvironment{#1*}[1][]{\def\@captype{#1}}{}%
  \input{#2}%
  \par\endgroup
}
\newcommand{\paperFloatSeparator}{\par\vskip\dblfloatsep\relax}
\makeatother

\title{\papertitlefont \modeltitle: Generalizable Humanoid World-Action Models with Latent-Action Pretraining and Routed Attention} 

\author{}

\definecolor{authorCoin}{HTML}{24577B}
\definecolor{authorEqual}{HTML}{654184}
\definecolor{authorLead}{HTML}{1E665A}
\definecolor{authorLink}{HTML}{0066CC}
\newcommand{\coinflipmark}{\scalebox{0.94}{\ensuremath{\circledcirc}}}
\newcommand{\equalcontribmark}{\ensuremath{\ast}}
\newcommand{\projectleadmark}{%
  \tikz[baseline=-0.12ex,x=0.129ex,y=0.129ex]{%
    \draw[line width=0.075ex,line cap=round,line join=round]
      (0,0) -- (0,14) -- (9,10.8) -- (0,7.6);}}

\newcommand{\contribauthor}[1]{\textbf{\textit{#1}}}

\newcommand{\projectpageurl}{https://yuewangwe.github.io/WE-Dream/}

\ifsubmission\else
\ifarxiv
  \newcommand{\authornamesup}[1]{\textsuperscript{\mdseries#1}}
  
  \newcommand{\authoraffilsup}[1]{\textsuperscript{\mdseries#1}}
  \newcommand{\arxivAuthorBlock}{%
    \begin{minipage}{\textwidth}
    \centering
    \normalfont\fontsize{11}{13.4}\selectfont
    \mbox{Liang Heng\authornamesup{1\kern1pt\coinflipmark\kern1pt\equalcontribmark}}\quad
    \mbox{Boqian Li\authornamesup{1\kern1pt\coinflipmark\kern1.6pt\projectleadmark\kern1pt\equalcontribmark}}\quad
    \mbox{Weiduo Yuan\authornamesup{2\kern1pt\equalcontribmark}}\quad
    \mbox{Hongyi Jing\authornamesup{2}}\quad
    \mbox{Songlin Wei\authornamesup{2}}\quad
    \mbox{Jionghao Wang\authornamesup{1}}\\
    \mbox{Xiawei Liu\authornamesup{2}}\quad
    \mbox{Muchen Xu\authornamesup{2}}\quad
    \mbox{Haoyi Lin\authornamesup{2}}\quad
    \mbox{Henghui Bao\authornamesup{1}}\quad
    \mbox{Haonan Chang\authornamesup{1}}\quad
    \mbox{Di Huang\authornamesup{1}}\quad
    \mbox{Yue Wang\authornamesup{1,2}}\par
    \mdseries
    \medskip
    {\fontsize{11}{15}\selectfont
      \authoraffilsup{1}WorldEngine AI\qquad
      \authoraffilsup{2}University of Southern California\par}
    \medskip
    {\normalfont\color{black}\fontsize{11}{15}\selectfont
      \begin{tabular}{@{}l@{\hspace{15pt}}l@{\hspace{15pt}}l@{}}
        \authornamesup{\coinflipmark}\enspace Ordered by coin flip &
        \authornamesup{\projectleadmark}\enspace Project lead &
        \authornamesup{\equalcontribmark}\enspace Equal contribution
      \end{tabular}\par}
    \medskip
    {\fontsize{12}{15}\selectfont\bfseries\urlstyle{same}%
      \href{\projectpageurl}{\textcolor{authorLink}{%
        \expandafter\nolinkurl\expandafter{\projectpageurl}}}\par}
    \end{minipage}%
  }
  \author{\arxivAuthorBlock}
  \hypersetup{
    pdfauthor={Liang Heng; Boqian Li; Weiduo Yuan; Hongyi Jing; Songlin Wei; Jionghao Wang; Xiawei Liu; Muchen Xu; Haoyi Lin; Henghui Bao; Haonan Chang; Di Huang; Yue Wang},
    pdftitle={WE-Dream: Generalizable Humanoid World-Action Models with Latent-Action Pretraining and Routed Attention}
  }
\fi
\fi

\usepackage{etoolbox}
\makeatletter
\patchcmd{\@maketitle}
  {\@specialpapernotice\mbox{}\vskip\@IEEEauthorblockconfadjspace
   \mbox{}\hfill\begin{@IEEEauthorhalign}\@author\end{@IEEEauthorhalign}\hfill\mbox{}\par}
  {\ifx\@author\@empty
     \@specialpapernotice
   \else
     \@specialpapernotice\mbox{}\vskip\@IEEEauthorblockconfadjspace
     \mbox{}\hfill\begin{@IEEEauthorhalign}\@author\end{@IEEEauthorhalign}\hfill\mbox{}\par
   \fi}
  {}{\PackageError{paper}{Empty-author spacing patch failed}{Check the ieeeconf title definition.}}
\ifsubmission\else
  \ifarxiv
    \let\@IEEEdynamictitlevspace\relax
    \let\@IEEEstatictitlevskip\relax
    \renewcommand{\@maketitle}{%
      \begingroup
      \centering
      {\@title\par}%
      \bigskip\nointerlineskip
      \noindent\@author\par
      \endgroup
    }
    \patchcmd{\abstract}{\bfseries\textit{Abstract}}{\textbf{\textit{Abstract}}}
      {}{\PackageError{paper}{ArXiv abstract typography patch failed}{Check the ieeeconf abstract definition.}}
  \fi
\fi
\makeatother

\begin{document}
\ifsubmission\else
  \ifarxiv
    \onecolumn
    \raggedbottom
  \fi
\fi
\bstctlcite{IEEEauthorlistcontrol}
\maketitle
\ifsubmission\else
  \ifarxiv
    \makeatletter
    \global\advance\@colht 5mm
    \global\advance\@colroom 5mm
    \global\vsize\@colroom
    \ifdim\pagegoal<\maxdimen \pagegoal=\dimexpr\pagegoal+5mm\relax \fi
    \makeatother
  \fi
\fi
\thispagestyle{plain}
\pagestyle{plain}

\begingroup
\makeatletter
\renewcommand{\@IEEEfigurecaptionsepspace}{\vskip 4pt\relax\nointerlineskip}
\makeatother
\newcommand{\paperTeaserContent}{%
  \centering
  \includegraphics[width=\linewidth]{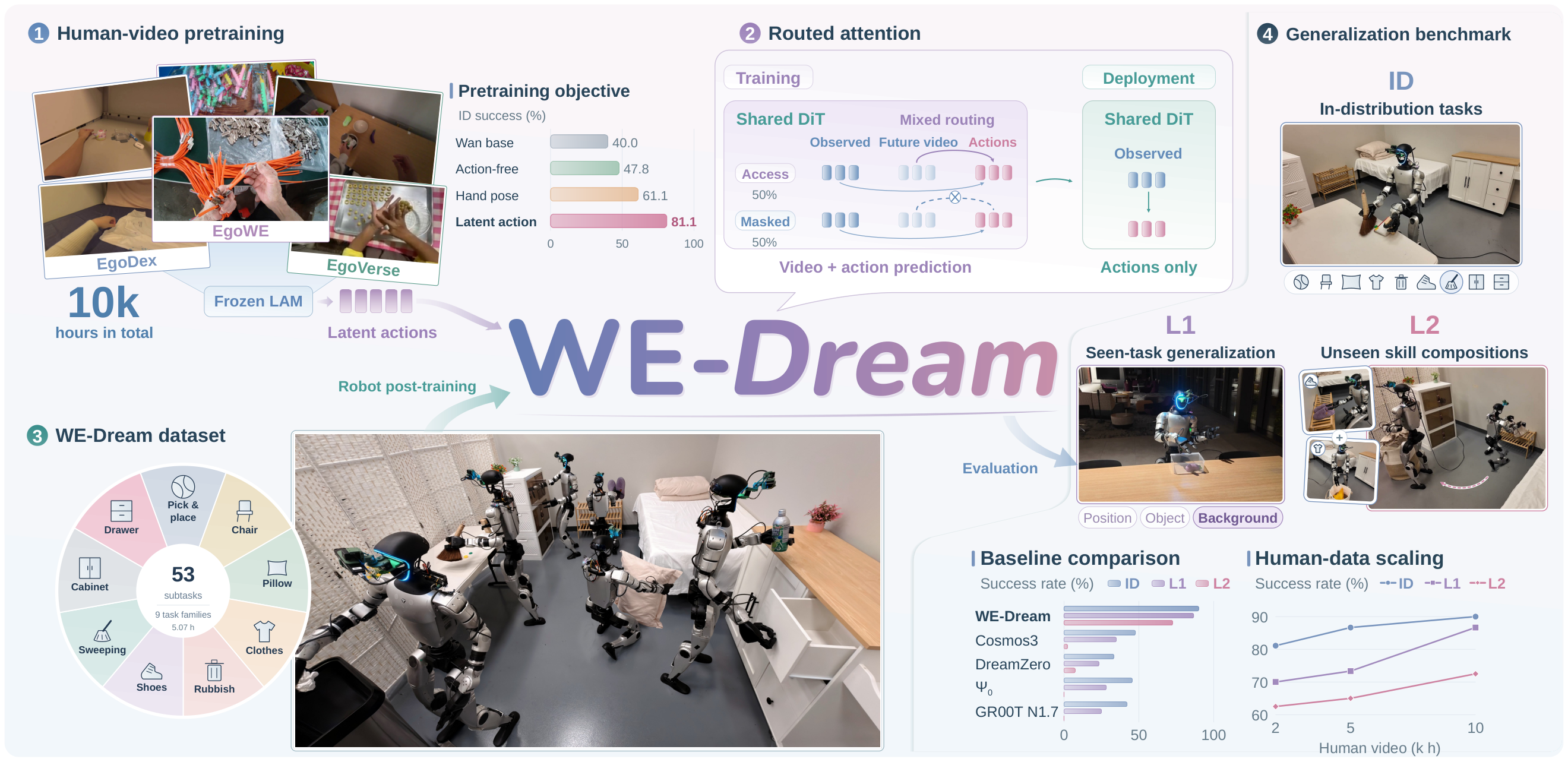}
  \captionof{figure}{\textbf{Overview of \modelname{}.}
  \textbf{(1) Human-video pretraining:} a frozen latent-action model provides
  supervision from human video; the inset compares pretraining objectives
  at the 2k-hour scale, with Wan base as a reference.
  \textbf{(2) Routed attention:} mixed-routing training supports action-only
  inference without generating future video.
  \textbf{(3) Robot dataset:} 5.07 hours of demonstrations across nine task families and
  53 instruction-defined subtasks. Each sector represents a task family;
  the room image combines separately photographed demonstrations.
  \textbf{(4) Evaluation benchmark:} in-distribution tasks (ID), changed
  positions, objects, and backgrounds (L1), and new skill compositions (L2).
  The accompanying plots compare the 10k-hour model with external baselines
  and show ID/L1/L2 success rates as pretraining scales from 2k to 10k hours.}
  \label{fig:teaser}
  \par
}
\newcommand{\paperDefaultTeaser}{%
  \setlength{\stripsep}{-9pt plus 1pt minus 1pt}
  \begin{strip}
    \paperTeaserContent
    \vspace{15pt}
  \end{strip}
}
\ifsubmission
  \paperDefaultTeaser
\else
  \ifarxiv
    \par\bigskip\nointerlineskip\noindent
    {\paperTeaserContent}
    \medskip\nointerlineskip
    \noindent
\begin{minipage}{\textwidth}
  \renewenvironment{abstract}
    {\normalfont\small\noindent\textbf{\textit{Abstract}}---\,\ignorespaces}
    {\par\normalfont\normalsize}
  \setlength{\multicolsep}{0pt}
  \begin{multicols}{2}
    \begin{abstract}
We introduce \modelname{}, a 16B-parameter humanoid world-action foundation model that transfers experience from up to 10k hours of human egocentric video to whole-body control through latent-action pretraining.
We equip \modelname{} with routed attention to enable efficient action-only inference without generating future video.
\DISCUSS{To evaluate both task acquisition and generalization, we introduce a room-scale real-robot benchmark built around nine long-horizon household tasks.}
We jointly post-train \modelname{} on these tasks to obtain a single generalist policy for Unitree G1, and evaluate its in-distribution performance (ID), generalization to new positions, objects, and backgrounds (L1), and ability to execute unseen compositions of learned skills (L2).
\DISCUSS{On this benchmark, \modelname{} outperforms the strongest external baseline in each setting by 42.2, 51.7, and 65.0 percentage points on ID, L1, and L2, respectively.}
Scaling latent-action pretraining from 2k to 10k hours improves downstream performance.
On the same 2k-hour dataset, latent-action pretraining yields stronger humanoid transfer than hand-pose supervision and action-free video pretraining, improving success over hand-pose supervision by 20.0, 33.3, and 40.0 percentage points on ID, L1, and L2, respectively.
In a separate ID ablation, efficient action-only inference achieves similar aggregate success to joint video-action inference within the same mixed-routing checkpoint, while mixed training improves both modes over their fixed-route counterparts.
With FP8 quantization and real-time chunking, action-only inference enables the 16B-parameter policy to run on a single RTX 5090 with $\sim$260\,ms latency ($2.9\times$ speedup over joint mode) with otherwise identical settings, while maintaining a continuous 30\,Hz whole-body action stream.
\textbf{Code, model weights, pretraining data, and real-robot data
are available for research purposes at
{\urlstyle{same}\href{\projectpageurl}{\textcolor{authorLink}{%
\expandafter\nolinkurl\expandafter{\projectpageurl}}}}.}
\end{abstract}

  \end{multicols}
\end{minipage}
\par\bigskip\nointerlineskip
\noindent\begin{minipage}[b]{\textwidth}
  {\color{authorEqual!55}\hrule height 0.5pt}\smallskip
  \normalfont\footnotesize\noindent
\textcolor{authorEqual}{\scalebox{1.15}{\equalcontribmark}\enspace{\fontfamily{phv}\bfseries\fontsize{9}{11}\selectfont Co-first Author Contributions.}}

\contribauthor{Liang Heng} led experimental planning, benchmark design, and
ID/L1/L2 evaluation protocol development, as well as whole-body teleoperation
pipeline optimization, G1 data collection, and real-robot evaluation.
He carried out data processing and pretraining for the 2k-hour latent-action and
action-free models, and handled G1 data processing and robot post-training.
\contribauthor{Boqian Li} led the project and model development. He proposed
latent-action pretraining for humanoid transfer and the
compositional-generalization evaluation, and designed and implemented the model
architecture, routed attention, and mixed-routing training. He accelerated
and scaled distributed training, and carried out data processing and
pretraining for the 5k/10k-hour latent-action scale-up and the 2k-hour hand-pose
model. He implemented action-only inference, cache-aware RTC,
quantization, and warm-up.
\contribauthor{Weiduo Yuan} trained the external baselines under a unified
protocol, collected G1 demonstrations, and conducted the ID/L1/L2 real-robot
evaluations. He optimized model deployment, reducing warm-up time and memory
pressure, and contributed to the whole-body teleoperation pipeline and the
design of the evaluation protocol.

\end{minipage}
\par

    \par\vfill
  \else
    \paperDefaultTeaser
  \fi
\fi
\endgroup

\ifsubmission
  
\else
  \ifarxiv
    \twocolumn
    \flushbottom
  \else
    
  \fi
\fi
\section{Introduction}
\label{sec:intro}

A household humanoid must coordinate manipulation with walking, turning, and
changes in body posture to carry out everyday tasks~\cite{wei2026simple}. It must also adapt to
unfamiliar objects and environments, and combine familiar skills according to
new instructions. Building on video-generation backbones, world-action models
(WAMs) offer a foundation for robot policies that generalize to
new tasks and environments~\cite{ye2026world,li2026causal}.
Collecting robot demonstrations for every combination of skill, object, and
scene is costly~\cite{zhao2025humanoid,heng2026humdex}. Human egocentric video captures everyday interactions
without requiring robot teleoperation, offering
a scalable source of transferable interaction knowledge for pretraining humanoid
WAMs~\cite{hoque2505egodex,zheng2602egoscale,wei2026psi_0}.

\emph{The first question is which action representation best supports scaling
humanoid WAMs with egocentric video.}
Prior human-to-robot learning methods use human wrist and hand poses as action
supervision~\cite{yang2025egovla,wei2026psi_0,zheng2602egoscale}.
Tracked hand poses provide explicit geometry, but human and robot hands differ
in size, joint structure, and degrees of freedom. Latent actions inferred from
visual
transitions~\cite{ye2025latent,bruce2024genie,gao2026dreamdojo,bi2026motus}
capture coarse-grained interaction semantics without prescribing human
hand kinematics, leaving embodiment-specific control to robot post-training. We compare hand-pose, latent-action, and action-free video objectives on the
same 2k-hour dataset in a pretraining ablation, alongside a baseline without
human-video pretraining. In this ablation, latent-action pretraining yields the strongest transfer on both
demonstrated tasks and unseen skill compositions. We further expand the
latent-action pretraining dataset to 5k and 10k hours, yielding further
gains in task success and generalization.

Deploying humanoid WAMs requires efficient inference~\cite{zhang2026mole}. Predicting video provides dense supervision during training, but generating future video increases inference cost. \emph{The second question is whether WAMs still need to generate future video at test time.}
Recent
action-centered WAMs retain video supervision while omitting future-video
generation at inference~\cite{yuan2026fast,ye2026gigaworld}. We propose routed attention to mix joint and action-only attention routes during training, and use action-only inference for deployment, avoiding future-video generation.

\DISCUSS{Beyond demonstrated tasks, a policy must handle new conditions and new
combinations of learned skills. To
assess both task acquisition and generalization, we introduce
a room-scale benchmark that evaluates a real humanoid at three levels. In-distribution (ID) evaluation measures acquisition of the
demonstrated tasks. L1 evaluates generalization to new object positions,
identities, or backgrounds while preserving task structure. L2 requires unseen
combinations of familiar skills learned across the training tasks. For
example, retrieving a bottle from a cabinet and disposing of it in a
pedal-operated trash can combines cabinet access, lateral bottle grasping
from drawer storage, and foot-actuated bin opening from rubbish disposal.
Such tasks challenge instruction following by requiring the policy to
select and sequence these skills according to a new instruction.}

We introduce \modelname{}, a 16B-parameter humanoid world-action foundation model that
combines latent-action pretraining with routed attention. We pretrain the model
on up to 10k hours of human egocentric video and jointly post-train it on nine
long-horizon household tasks to obtain a single language-conditioned policy for
Unitree G1.

Our study makes three contributions:
\begin{itemize}
  \item \DISCUSS{\textbf{Scaling humanoid WAMs from egocentric video via latent actions.} We identify latent-action prediction as the most effective pretraining objective for humanoid transfer through comparisons with hand-pose supervision, action-free video pretraining, and a baseline without human-video pretraining. At the 2k-hour pretraining scale, latent-action pretraining improves success over hand-pose supervision by 32.7\%, 90.9\%, and 177.8\% relative on ID, L1, and L2, respectively. Scaling latent-action pretraining to 2k, 5k, and 10k hours yields ID success rates of 81.1\%, 86.7\%, and 90.0\%, respectively.}
  \item \textbf{Enabling efficient whole-body control with routed attention.} We propose routed attention, mixing joint and action-only paths during training and using action-only inference for deployment. An ID ablation shows higher success with mixed-routing training than with fixed-route training; action-only inference achieves similar aggregate success to joint video-action inference from the same checkpoint. Combining FP8 quantization and real-time chunking~\cite{black2026real}, we deploy the 16B-parameter policy on a single RTX 5090 with $\sim$260\,ms latency, a $2.9\times$ speedup over joint inference with otherwise identical settings, and continuous 30\,Hz whole-body action execution.
  \item
\DISCUSS{\textbf{Benchmarking humanoid in-distribution performance and generalization.}
We introduce a real-humanoid benchmark that evaluates in-distribution performance (ID), generalization to new positions, objects, and backgrounds (L1), and the ability to execute unseen compositions of learned skills (L2) within one multi-task setting. \modelname{} improves success rates by 42.2, 51.7, and 65.0 percentage points over the strongest external baseline in each of ID, L1, and L2, respectively.}
\end{itemize}

\begin{figure*}[t]
    \centering
    \includegraphics[width=\textwidth]{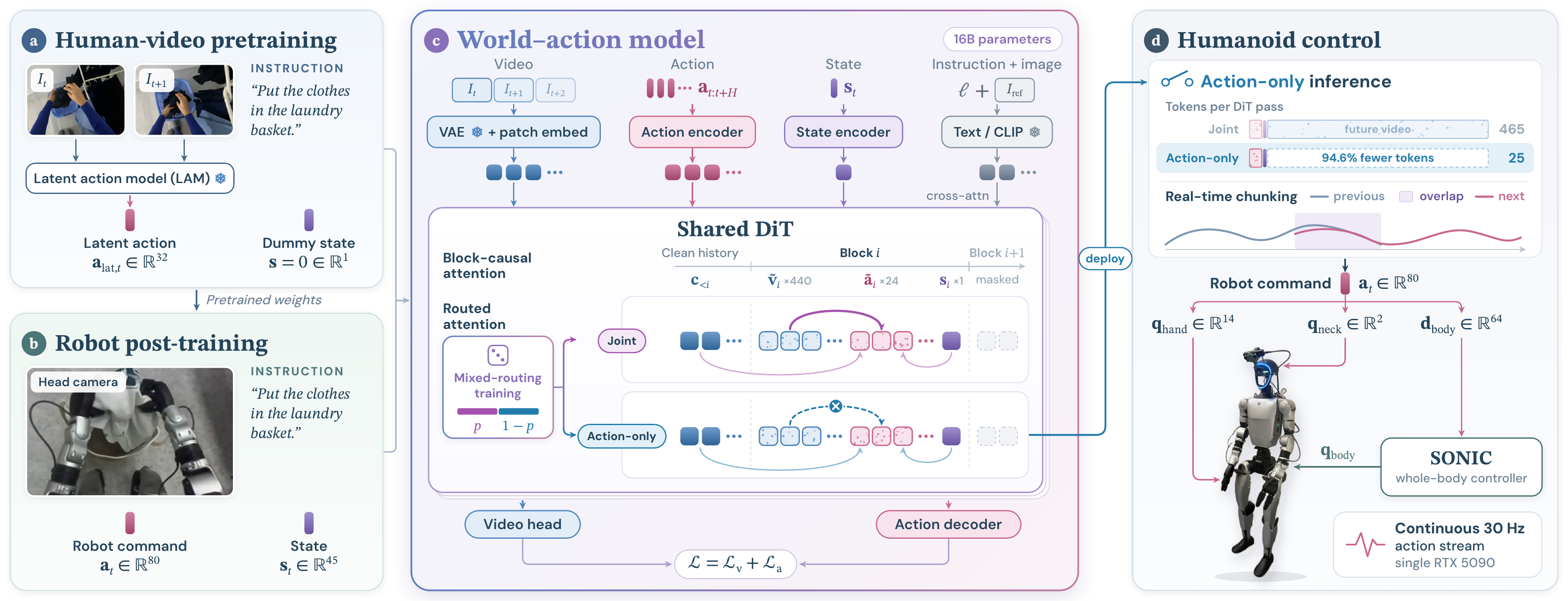}
    \caption{\textbf{Model architecture, training, and humanoid control.}
    (a) Human-video pretraining uses latent-action targets extracted by a frozen
    latent action model (LAM). (b) Robot post-training adapts the pretrained
    model to humanoid commands and states. (c) Both stages use a shared DiT
    with block-causal attention. Mixed-routing training randomly selects the
    joint or action-only route with probabilities $p$ and $1-p$. The routes differ only in whether action
    queries read the noisy future-video tokens $\tilde{\mathbf{v}}_i$; both
    are trained with video and action flow-matching losses. Arcs
    indicate information flow to action queries; see
    Fig.~\ref{fig:attention_taxonomy} for detailed masks. Slim bars denote
    single-time vectors and squares denote encoded tokens; counts give tokens
    per temporal block.
    (d) The deployed policy runs the same checkpoint in action-only mode,
    updating 25 instead of 465 tokens per DiT pass at the default input size.
    With real-time chunking, it supplies a continuous 30\,Hz command stream on
    a single RTX 5090. SONIC converts latent body commands into body joint
    targets, while hand and neck targets are executed directly.}
    \label{fig:architecture}
\end{figure*}

\section{Related Work}
\label{sec:related}

\subsection{Human Egocentric Video for Robot Learning}

Human video broadens robot learning beyond teleoperated demonstrations~\cite{heng2025vitacformer}, but
leaves a choice of how to represent the demonstrated actions~\cite{heng2025rwor}.
EgoVLA, $\Psi_0$, and EgoScale use explicit human motion targets to transfer
egocentric experience to robot
policies~\cite{yang2025egovla,wei2026psi_0,zheng2602egoscale}.
Latent action models instead infer compact transition codes from
video~\cite{bruce2024genie,ye2025latent,gao2026dreamdojo}:
LAPA uses them for policy pretraining, while DreamDojo scales latent-action
conditioning for robot world models. We study which action representation best supports scaling humanoid WAMs with human video. We compare hand-pose,
latent-action, and action-free objectives on the same human-video data, then
scale the latent-action recipe and evaluate transfer to humanoid whole-body
skills and unseen skill compositions.

\subsection{Training and Inference in World--Action Models}

World--action models connect video-generative priors to control by jointly
predicting future observations and
actions~\cite{ye2026world,li2026causal,yuan2026spatialumidreamscalingworldaction}.
Motus supports multiple video--action prediction modes within a unified
model~\cite{bi2026motus}.
Fast-WAM and GigaWorld-Policy retain video supervision while allowing action
inference without future-video
generation~\cite{yuan2026fast,ye2026gigaworld}; Fast-WAM also compares
controlled variants to examine the roles of video co-training and test-time
imagination. Building on these advances, we ask how joint and action-only
prediction should be combined during training and used at inference.
Our routed attention mixes joint and action-only routes during training, with action-only inference used for deployment. Our ablation compares this choice with joint inference from the same checkpoint and evaluates mixed-routing training against fixed-route training.

\section{Method}
\label{sec:method}

\subsection{Overview}
\label{subsec:overview}

Given a language instruction $\ell$, an observation history $o_{\leq t}$
comprising the current and retained past head-camera observations, and
proprioceptive state $\mathbf{s}_t$, our policy predicts a whole-body action chunk
$\mathbf{a}_{t:t+H}=(\mathbf{a}_t,\ldots,\mathbf{a}_{t+H-1})$. We first pretrain on
human egocentric video with latent-action targets, then adapt the pretrained model
to the humanoid state and action spaces through multi-task robot post-training.

Initialized from Wan2.1-I2V-14B~\cite{wan2025wan}, the model shares a world--action
backbone across both stages. During training, routed attention controls whether
action queries attend to future video, switching between joint and action-only
routes. We use \actiononly{} inference for deployment.
Fig.~\ref{fig:architecture} summarizes the model architecture, two-stage training,
and deployment system.
Pretraining data and implementation details are provided in
Appendices~\ref{sec:appendix_pretraining} and~\ref{sec:appendix_exp}.

\subsection{Shared World--Action Backbone}
\label{subsec:architecture}

\subsubsection{Shared computation}
As shown in Fig.~\ref{fig:architecture}\,(c), video frames are encoded by a frozen VAE~\cite{wan2025wan} and embedded
into tokens, while action and state vectors use separate trainable input
encoders. These interfaces map all three modalities to the same hidden
dimension for processing by a shared DiT. Frozen UMT5-XXL~\cite{chung2023unimax}
and CLIP~\cite{radford2021learning} encode the instruction $\ell$ and reference
image $I_{\mathrm{ref}}$, respectively, for cross-attention conditioning.
After the shared blocks, a video head and an
action decoder predict the respective flow velocities.

\subsubsection{Temporal organization}
\label{subsubsec:attention}
For each video sequence, we retain the first frame's VAE latent as a reference and divide the remaining latent frames into temporal blocks. Each block contains video latents, the corresponding action chunk, and one state token. During teacher-forcing training, block-causal attention allows the model to denoise each block's video and actions using preceding clean observations as context~\cite{ye2026world}. Let $\mathbf{c}_{<i}$ denote the clean video tokens preceding block $i$, $\tilde{\mathbf{v}}_i$ and $\tilde{\mathbf{a}}_i$ its noisy video and action
tokens, and $\mathbf{s}_i$ its clean state token. Video queries read
$\{\mathbf{c}_{<i},\tilde{\mathbf{v}}_i,\tilde{\mathbf{a}}_i,\mathbf{s}_i\}$.
Action queries always read
$\{\mathbf{c}_{<i},\tilde{\mathbf{a}}_i,\mathbf{s}_i\}$; access to
$\tilde{\mathbf{v}}_i$ is controlled by the routed attention introduced in Section~\mbox{\ref{subsec:routing}}.

\subsubsection{Flow-matching objective}

We use flow matching for video and action prediction in both training stages~\cite{lipman2022flow}. Within each temporal block, video and actions share a uniformly sampled timestep index $\tau$. For each clean sample $x$, we sample independent noise $\epsilon\sim\mathcal{N}(0,I)$ and construct

\begin{equation}
\label{eq:flow_interpolation}
x_\tau=(1-\sigma_\tau)x+\sigma_\tau\epsilon,
\qquad u=\epsilon-x,
\end{equation}

where $\sigma_\tau$ is the noise level and $u$ is the target velocity. We minimize

\begin{equation}
\label{eq:loss}
\mathcal{L}=
\mathbb{E}\!\left[w(\tau)\operatorname{MSE}_{\mathrm{v}}
(v_\theta^{\mathrm{v}},u^{\mathrm{v}})\right]
+\mathbb{E}\!\left[w(\tau)\operatorname{MSE}_{\mathrm{a}}
(v_\theta^{\mathrm{a}},u^{\mathrm{a}})\right].
\end{equation}

$v_\theta$ denotes the predicted velocity and $w(\tau)$ the timestep weight. Each MSE averages the masked errors for video or actions separately, and the two terms have equal weight.

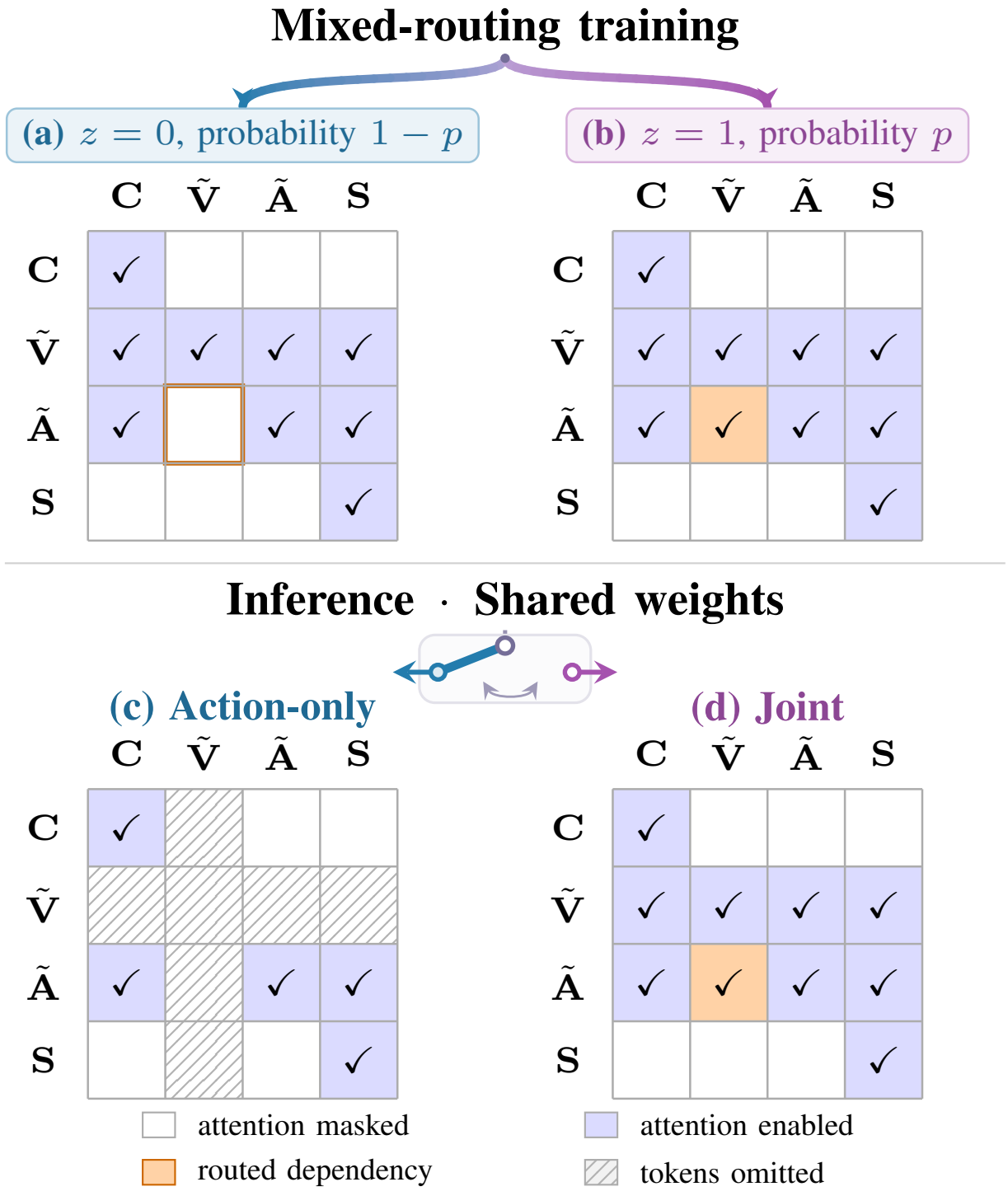
\begin{figure}[t]
\centering
\begingroup
\definecolor{routeblue}{HTML}{247CAD}
\definecolor{routeviolet}{HTML}{A552AE}
\definecolor{routemix}{HTML}{756E98}
\definecolor{routeorigin}{HTML}{BCA6D8}

\newcommand{\attncell}[2]{%
  \fill[blue!14] ({0.80+0.52*#2},{1.34-0.52*#1}) rectangle ++(0.52,0.52);
  \node at ({1.06+0.52*#2},{1.60-0.52*#1}) {\scriptsize$\checkmark$};}
\newcommand{\trainingbase}{%
  \attncell{0}{0}%
  \attncell{1}{0}\attncell{1}{1}\attncell{1}{2}\attncell{1}{3}%
  \attncell{2}{0}\attncell{2}{2}\attncell{2}{3}%
  \attncell{3}{3}}

\newcommand{\fullpanel}[5]{%
\begin{scope}[shift={(#1,#5)}]
  \ifnum#3<2
    \ifnum#3=0\def\routecolor{routeblue}\else\def\routecolor{routeviolet}\fi
    \node[font=\scriptsize, align=center, rounded corners=2pt,
      draw=\routecolor!45, fill=\routecolor!9, text=\routecolor!85!black,
      inner xsep=3pt, inner ysep=2pt]
      at (1.84,2.58) {\textbf{#2}, probability #4};
  \else
    \node[font=\footnotesize\bfseries, text width=3.5cm, align=center]
      at (1.84,2.46) {#2};
  \fi

  \begin{scope}[shift={(1.84,1.86)},scale=1.12,shift={(-1.84,-1.86)}]
  \ifnum#3<2
    \trainingbase
  \else
    \ifnum#3=2
      \path[fill=gray!10, pattern=north east lines, pattern color=gray!60]
        (0.80,0.82) rectangle ++(2.08,0.52)
        (1.32,-0.22) rectangle ++(0.52,2.08);
      \attncell{0}{0}
      \attncell{2}{0}\attncell{2}{2}\attncell{2}{3}
      \attncell{3}{3}
    \else
      \trainingbase
    \fi
  \fi

  \ifnum#3=0
    \draw[orange!80!black, line width=0.9pt]
      (1.32,0.30) rectangle ++(0.52,0.52);
  \else\ifnum#3=1
    \fill[orange!35] (1.32,0.30) rectangle ++(0.52,0.52);
    \node[font=\scriptsize\bfseries] at (1.58,0.56) {$\checkmark$};
  \else\ifnum#3=3
    \fill[orange!35] (1.32,0.30) rectangle ++(0.52,0.52);
    \node[font=\scriptsize\bfseries] at (1.58,0.56) {$\checkmark$};
  \fi\fi\fi

  \foreach \i in {0,...,4} {
    \draw[gray!65] ({0.80+0.52*\i},-0.22) -- ({0.80+0.52*\i},1.86);
    \draw[gray!65] (0.80,{-0.22+0.52*\i}) -- (2.88,{-0.22+0.52*\i});
  }
  \foreach \x/\lab in {1.06/$\mathbf{C}$,1.58/$\tilde{\mathbf{V}}$,
                         2.10/$\tilde{\mathbf{A}}$,2.62/$\mathbf{S}$}
    \node[font=\scriptsize] at (\x,2.10) {\lab};
  \foreach \y/\lab in {1.60/$\mathbf{C}$,1.08/$\tilde{\mathbf{V}}$,
                         0.56/$\tilde{\mathbf{A}}$,0.04/$\mathbf{S}$}
    \node[font=\scriptsize] at (0.50,\y) {\lab};
  \end{scope}
\end{scope}}

\newcommand{\routebranch}[2]{%
  \foreach \segment in {0,...,23} {
    \pgfmathsetmacro{\startfrac}{\segment/24}
    \pgfmathsetmacro{\endfrac}{(\segment+1)/24}
    \pgfmathtruncatemacro{\colorfrac}{100*\endfrac}
    \draw[draw=#2!\colorfrac!routeorigin,line width=1.65pt,line cap=round]
      ({3.815*(1-3*\startfrac^2+2*\startfrac^3)+#1*(3*\startfrac^2-2*\startfrac^3)},
       {3.16*(1-\startfrac)^3+3*2.93*(1-\startfrac)^2*\startfrac+3*3.10*(1-\startfrac)*\startfrac^2+2.80*\startfrac^3}) --
      ({3.815*(1-3*\endfrac^2+2*\endfrac^3)+#1*(3*\endfrac^2-2*\endfrac^3)},
       {3.16*(1-\endfrac)^3+3*2.93*(1-\endfrac)^2*\endfrac+3*3.10*(1-\endfrac)*\endfrac^2+2.80*\endfrac^3});
  }
  \draw[-{Stealth[length=3.5pt,width=4pt]},#2,line width=1.65pt]
    (#1,2.86) -- (#1,2.80);}

\resizebox{\linewidth}{!}{%
\begin{tikzpicture}[x=0.90cm,y=0.90cm]
\node[font=\small\bfseries] at (3.815,3.38)
  {Mixed-routing training};
\routebranch{1.84}{routeblue}
\routebranch{5.79}{routeviolet}
\fill[routemix] (3.815,3.16) circle[radius=0.035];
\fullpanel{0.00}{(a) $z=0$}{0}{$1-p$}{0}
\fullpanel{3.95}{(b) $z=1$}{1}{$p$}{0}

\draw[gray!35,line width=0.35pt] (0.05,-0.64) -- (7.58,-0.64);
\node[font=\small\bfseries,inner sep=1pt] (inference) at (3.815,-0.94)
  {Inference\enspace$\cdot$\enspace Shared weights};
\draw[routemix!75,line width=0.8pt] (inference.south) -- (3.815,-1.26);
\begin{scope}[shift={(0,0.22)}]
\draw[rounded corners=3pt, draw=routemix!20, fill=routemix!3,
  line width=0.5pt] (3.17,-1.40) rectangle (4.46,-1.91);
\draw[<-, >=stealth, routeblue, line width=0.95pt]
  (2.97,-1.68) -- (3.31,-1.68);
\draw[->, >=stealth, routeviolet, line width=0.95pt]
  (4.32,-1.68) -- (4.66,-1.68);
\draw[routeblue,line width=1.7pt,line cap=round]
  (3.815,-1.48) -- (3.31,-1.68);
\draw[routeblue,fill=routeblue!15,line width=0.85pt]
  (3.31,-1.68) circle[radius=0.055];
\draw[routeviolet,fill=white,line width=0.85pt]
  (4.32,-1.68) circle[radius=0.055];
\draw[routemix,fill=white,line width=0.85pt]
  (3.815,-1.48) circle[radius=0.060];
\draw[<->,>=stealth,routemix!70,line width=0.45pt]
  (3.65,-1.75) .. controls (3.73,-1.88) and (3.98,-1.88) .. (4.06,-1.75);
\end{scope}
\begin{scope}[shift={(0,-4.20)}]
  \fullpanel{0.00}{\textcolor{routeblue!85!black}{(c) Action-only}}{2}{}{0}
  \fullpanel{3.95}{\textcolor{routeviolet!85!black}{(d) Joint}}{3}{}{0}
\end{scope}
\end{tikzpicture}%
}

\makebox[\linewidth][c]{%
\begin{tikzpicture}[font=\scriptsize]
  \draw[gray!65] (0,0) rectangle (0.26,0.20);
  \node[anchor=west] at (0.32,0.10) {attention masked};
  \fill[blue!14] (3.55,0) rectangle (3.81,0.20);
  \draw[gray!65] (3.55,0) rectangle (3.81,0.20);
  \node[anchor=west] at (3.87,0.10) {attention enabled};
  \fill[orange!35] (0,-0.38) rectangle (0.26,-0.18);
  \draw[orange!80!black] (0,-0.38) rectangle (0.26,-0.18);
  \node[anchor=west] at (0.32,-0.28) {routed dependency};
  \fill[gray!10] (3.55,-0.38) rectangle (3.81,-0.18);
  \path[pattern=north east lines, pattern color=gray!60]
    (3.55,-0.38) rectangle (3.81,-0.18);
  \draw[gray!65] (3.55,-0.38) rectangle (3.81,-0.18);
  \node[anchor=west] at (3.87,-0.28) {tokens omitted};
\end{tikzpicture}%
}
\endgroup

\caption{\textbf{Routed attention in training and inference.}
(a,b) Mixed-routing training samples the action-only or joint route with
probabilities $1-p$ and $p$.
The same checkpoint supports (c) action-only inference and (d) joint inference. Rows are queries and columns are keys:
$\mathbf{C}$ groups preceding clean visual context; $\tilde{\mathbf{V}}$, $\tilde{\mathbf{A}}$, and $\mathbf{S}$ denote
noisy future video, noisy actions, and state, respectively.
Orange highlights the routed action-to-video dependency
(Eq.~\eqref{eq:routing}); hatching marks omitted tokens.}
\label{fig:attention_taxonomy}
\end{figure}

\subsection{Routed Attention}
\label{subsec:routing}

We introduce routed attention to control whether action queries can read
future-video tokens. At inference, \jointmode{} mode denoises future video and
actions together, whereas \actiononly{} mode predicts actions from observed
context without generating future video (Fig.~\ref{fig:attention_taxonomy}\,(c,d)). Mixed-routing training randomly selects between the two attention routes.

Let $p$ be the probability of using the joint route and draw
$z\sim\operatorname{Bernoulli}(p)$. The token groups visible to action queries in
block $i$ are

\begin{equation}
\label{eq:routing}
\mathcal{K}^{\mathrm{a}}_i(z)
=\{\mathbf{c}_{<i},\tilde{\mathbf{a}}_i,\mathbf{s}_i\}
\cup
\begin{cases}
\{\tilde{\mathbf{v}}_i\}, & z=1,\\
\varnothing, & z=0.
\end{cases}
\end{equation}

Only action queries change access to future-video tokens; both routes retain the video-prediction path (Fig.~\ref{fig:attention_taxonomy}\,(a,b)).

We use mixed-routing training with $p=0.5$ and action-only inference for
deployment. Section~\ref{subsec:routing_results} evaluates this choice against
fixed-route training with $p=0$ or $p=1$, and against joint inference from
the same mixed-routing checkpoint.

\begin{figure*}[t]
    \centering
    \includegraphics[width=\textwidth]{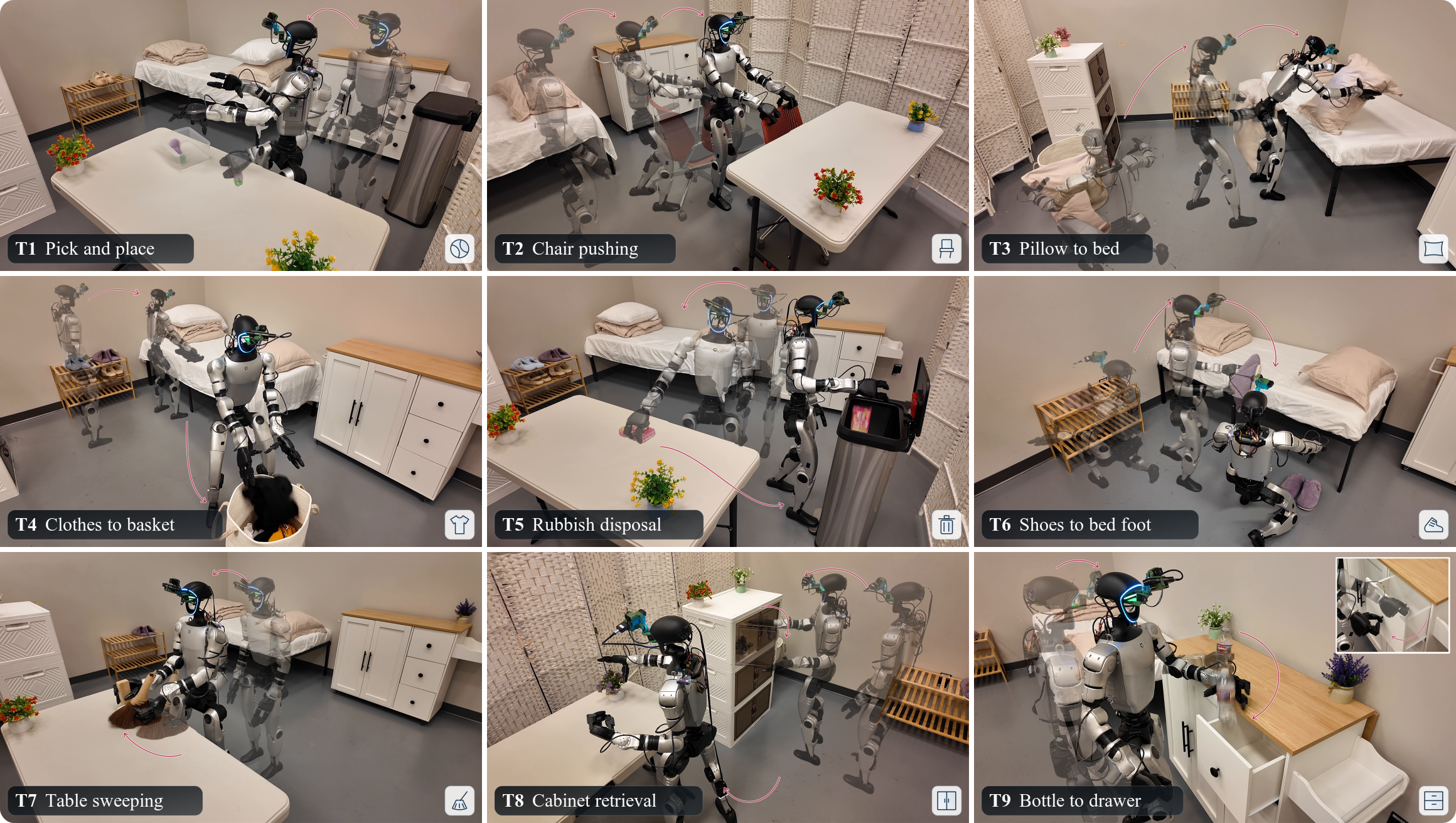}
\caption{\DISCUSS{\textbf{Nine in-distribution humanoid tasks.}
The task suite covers household manipulation involving whole-body motions
such as walking, turning, and kneeling. Overlaid poses and arrows illustrate
task progression, with earlier stages shown translucently.
Task identifiers T1--T9 are used consistently throughout the in-distribution
results. T9 stores bottles in a drawer; its inset shows drawer interaction.}}
    \label{fig:benchmark}
\end{figure*}

\subsection{Egocentric Action Pretraining}
\label{subsec:pretraining}

\subsubsection{Data}
We combine approximately 822 hours from EgoDex~\cite{hoque2505egodex} and 1{,}166 hours
from EgoVerse~\cite{punamiya2026egoverse} after preprocessing. EgoDex focuses
on dexterous manipulation, while EgoVerse covers everyday activities across
varied environments; both provide tracked hand poses. This
2k-hour dataset is used to compare the pretraining targets below.

For larger-scale latent-action pretraining, we augment the 2k-hour dataset with nested 3k- and 8k-hour subsets of \dataname{}, yielding 5k- and 10k-hour settings, respectively.
\dataname{} is our in-house dataset of human egocentric videos
covering assembly, crafting, packaging, and other manual activities.
Both subsets are sampled to have similar distributions of recording-session durations.

\subsubsection{Pretraining targets}
We compare three objectives on the same 2k-hour pretraining dataset to identify an effective action representation for
humanoid transfer.

\paragraph{Latent action ($\mathbf{a}_{\mathrm{lat}}\in\mathbb{R}^{32}$)}
A frozen latent action model (LAM)~\cite{gao2026dreamdojo} encodes consecutive
frames into $\mathbf{a}_{\mathrm{lat},t}=E_{\mathrm{LAM}}(I_t,I_{t+1})$.
The LAM was trained to reconstruct the next frame from the current frame and
this code. This visual-transition target captures coarse-grained
interaction semantics without prescribing human hand kinematics.

\paragraph{Hand pose ($\mathbf{a}_{\mathrm{hand}}\in\mathbb{R}^{48}$)}
We use tracked hand poses as geometric targets. Each hand contributes a 3D
wrist position, a 6D rotation representation~\cite{zhou2019continuity}, and five
3D fingertip positions, expressed in a unified egocentric frame after source-specific
coordinate transforms.

\paragraph{Action-free video}
We replace action targets with zeros and disable the action loss. This adapts
the model through video prediction alone while retaining the action-token
interface used for robot post-training.

For all three objectives, human-video pretraining starts from
Wan2.1~\cite{wan2025wan} with the same routing probability, followed by the same
robot post-training protocol. The \emph{Wan base} reference uses the same
initialization but skips human-video pretraining and proceeds directly to
robot post-training.

\subsubsection{Configuration}

Human pretraining uses a one-dimensional zero dummy state.
We update the full DiT while keeping the VAE, text encoder, image encoder, and LAM
frozen. The 10k-hour model is pretrained for 50k steps on 152 H100 GPUs with batch
size 4 per device (608 globally), peak learning rate $6\times10^{-5}$, and a cosine
schedule. We use FSDP2 for distributed training.

\subsection{Post-Training on Unitree G1}
\label{subsec:finetuning}

\subsubsection{Robot interface}

For Unitree G1, $\mathbf{a}\in\mathbb{R}^{80}$ concatenates
$[\mathbf{q}_{\mathrm{hand}},\,
\mathbf{q}_{\mathrm{neck}},\,\mathbf{d}_{\mathrm{body}}]$, where
$\mathbf{q}_{\mathrm{hand}}\in\mathbb{R}^{14}$ contains joint-position targets for both hands,
$\mathbf{q}_{\mathrm{neck}}\in\mathbb{R}^{2}$ contains neck pitch and yaw targets,
and $\mathbf{d}_{\mathrm{body}}\in\mathbb{R}^{64}$ is the latent body command
for the SONIC controller~\cite{luo2026sonic}. The state
$\mathbf{s}\in\mathbb{R}^{45}$ concatenates 29 body, 14 hand, and 2 neck
joint positions.

We inherit the pretrained weights and reinitialize
only the parameters whose shapes change with the robot state and action dimensions.
All trainable parameters are then jointly optimized on robot demonstrations.

We jointly post-train a single policy on the nine household tasks in
Fig.~\ref{fig:benchmark}, using mixed-routing training with $p=0.5$
unless otherwise noted. Post-training runs for 32k steps on eight H100 GPUs with batch size 4 per
device (32 globally), peak learning rate $10^{-5}$ and a cosine schedule.

\subsection{Efficient Inference and Deployment}
\label{subsec:deployment}

Continuous whole-body control requires the robot to keep executing actions while
the next chunk is predicted. During walking, kneeling, or rising, stale body
commands can destabilize motion. Our deployment combines inference acceleration, quantization, and real-time chunking to sustain a continuous 30\,Hz action stream (Fig.~\ref{fig:architecture}\,(d)). SONIC~\cite{luo2026sonic} reads the latest body command and robot state in a 50\,Hz feedback loop to generate body joint targets $\mathbf{q}_{\mathrm{body}}$.

\textbf{Acceleration and quantization.}
Action-only inference removes future-video denoising. At the configured input resolution, each DiT denoising forward pass processes 25 action/state tokens, compared with 465 video/action/state tokens in joint mode, reducing the active sequence length by 94.6\%. We cache the keys and values of observed video tokens and reuse them across denoising passes and subsequent chunks. Classifier-free guidance~\cite{ho2022classifier} is applied only to video, so the action-only path also skips the unconditional DiT pass. At selected denoising steps, we reuse the latest predicted velocity to further accelerate inference. We use FP8 E4M3 for DiT linear-layer weights and activations, weight-only FP8 for text-encoder linear layers, INT8 for the text-embedding matrix, and FP8 for self-attention KV caches, while attention uses BF16 inputs. Together with blockwise loading, quantization reduces peak allocated GPU memory by approximately 46\% relative to the BF16 baseline, supporting deployment on a single RTX 5090.

%
%


\textbf{Real-time chunking.}
We use real-time chunking (RTC)~\cite{black2026real} to overlap prediction
and execution, generating $H=24$ actions and replanning every $S=12$ actions.
Pseudoinverse guidance~\cite{song2023pseudoinverse} encourages continuity
across chunks using a soft mask that emphasizes the committed prefix
and tapers over the remaining overlap. We approximate the denoised-action Jacobian by the identity, avoiding
backpropagation through the quantized DiT.


\section{Experiments}
\label{sec:experiments}

We evaluate how egocentric pretraining supports humanoid
loco-manipulation, from acquiring demonstrated tasks to handling changed
conditions and composing learned skills. We compare pretraining
objectives, data scales, and existing policies on in-distribution (ID)
tasks, then evaluate seen-task generalization (L1) and compositional generalization (L2) (Section~\ref{subsec:generalization_results}). A separate ID
ablation tests the training and inference choices enabled by routed
attention.

\begin{figure*}[t]
\centering
\includegraphics[width=\textwidth]{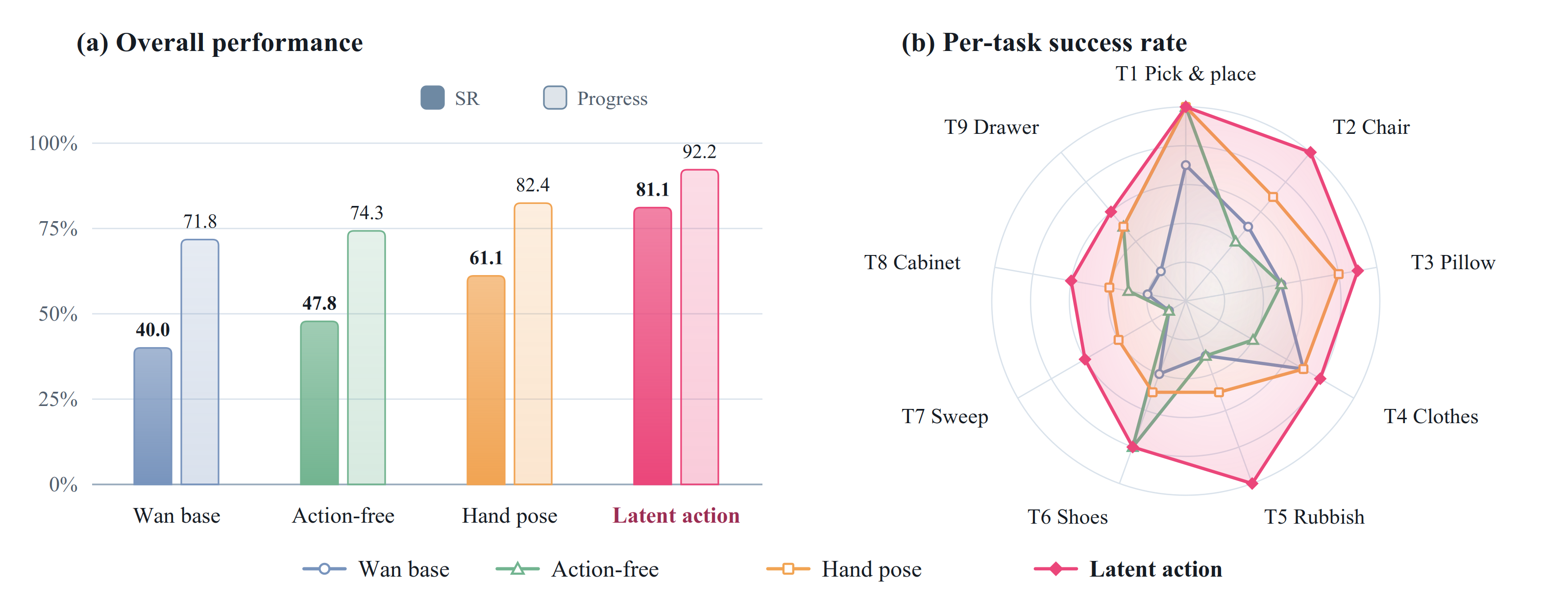}
\caption{\DISCUSS{\textbf{Egocentric pretraining objectives.}
(a) Overall SR and task progress use darker and lighter bars, respectively;
(b) per-task SR uses a 0--100\% radial scale and the task identifiers in
Fig.~\ref{fig:benchmark}. The three ego-pretrained models share the same
2k-hour video subset; Wan base receives no additional egocentric pretraining.
Each model is evaluated on ten trials per task ($N{=}90$), with tasks
weighted equally in the overall scores.}}
\label{fig:pretrain_objective}
\end{figure*}

\subsection{Experimental Setup}
\label{subsec:exp_setup}

\DISCUSS{We evaluate on a Unitree G1 equipped with two 7-DOF Dex3-1 dexterous hands,
a two-degree-of-freedom TWIST2 neck~\cite{ze2025twist2}, and a neck-mounted
ZED Mini stereo camera. Our robot demonstration dataset contains 5.07 hours
covering nine household task families and 53 instruction-defined subtasks,
with 5--10 demonstrations per subtask. These tasks combine manipulation with
whole-body motions such as walking, turning, and kneeling
(Fig.~\ref{fig:benchmark}). All compared models are post-trained on this
shared dataset and use the same head-camera RGB observations and robot
action interface described in Section~\ref{subsec:finetuning}.}

We conduct ten trials per ID task across its subtasks, and ten trials per L1 condition or L2 composition, yielding 90, 60, and 40 trials per model, respectively. Evaluation instructions, objects,
and starting configurations are matched across models within each task or
condition. Both L1 and L2 use the ID checkpoints without additional training.

We report success rate (SR), the proportion of trials completing all task
stages, and task progress, the fraction of stages completed in each trial.
Stage counts are task-specific. For both metrics, we average over
trials within each task or condition then average equally across tasks
or conditions.
\DISCUSS{Appendix~\ref{sec:appendix_evaluation} details the robot data,
evaluation protocol, and complete task-level results.}


\subsection{Latent-Action Pretraining Improves Humanoid Transfer}
\label{subsec:pretrain_results}
\begin{figure*}[t]
\centering
\paperFloatContent{figure}{Figs/scaling_mock}
\paperFloatSeparator
\paperFloatContent{table}{Tabs/baselines_id}
\end{figure*}

Which supervision target best transfers egocentric video knowledge to
humanoid loco-manipulation? We compare action-free, hand-pose, and
latent-action pretraining on the same 2k-hour dataset with the same
initialization. The three pretraining objectives use the same update counts
and effective batch sizes. Wan base
provides a reference without egocentric pretraining. All four models share
the robot post-training and action-only inference protocol.

Latent-action pretraining achieves 81.1\% overall SR, exceeding hand-pose
supervision by 20.0 percentage points and outperforming both action-free
pretraining and Wan base (Fig.~\ref{fig:pretrain_objective}). Its advantage
over hand-pose supervision extends to eight of the nine tasks.

The differences are particularly evident in tasks requiring coordinated
whole-body motion. In our observations, the hand-pose-pretrained model
failed to lift its foot sufficiently to operate the rubbish-bin pedal and
lost balance while kneeling to retrieve shoes. These failures involve
lower-body motion and postural stability, beyond hand manipulation alone.
Latent actions derived from visual transitions may provide richer
supervision for such coordinated motion than hand-centric pose targets,
offering a possible explanation for the observed transfer advantage.

\subsection{Scaling Pretraining Improves Downstream Performance}
\label{subsec:scaling_results}
\begin{figure*}[t]
\centering
\includegraphics[width=\textwidth]{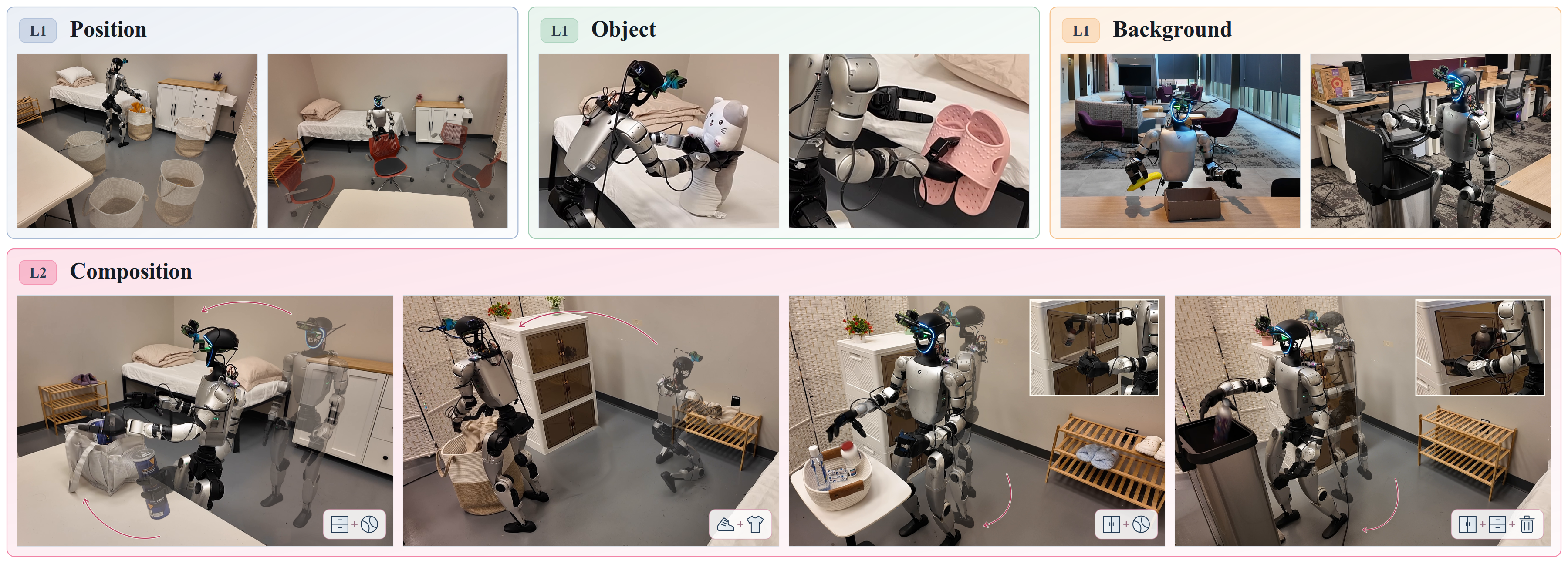}
\caption{\DISCUSS{\textbf{Generalization task illustrations.}
Top row (L1), left to right: laundry-basket and chair position changes,
pillow and shoe replacements, and pick-and-place and rubbish disposal
in new backgrounds. Bottom row (L2), left to right: pack chips, collect
clothes, organize medicine, and discard a bottle.
Position panels overlay different object placements; object and background panels use single
frames. L2 temporal overlays show earlier poses translucently and the final
pose opaquely; the insets show cabinet interaction. Corner icons identify
the contributing ID tasks.
}}
\label{fig:generalization_rollouts}
\paperFloatSeparator
\paperFloatContent{figure}{Figs/l1_generalization}
\end{figure*}

We examine how scaling latent-action pretraining from 2k to 10k hours
affects downstream humanoid performance. We evaluate models pretrained on 2k, 5k, and 10k hours of human video using the same robot post-training protocol and demonstration dataset.
For each data scale, robot post-training starts from the final 50k-step
pretraining checkpoint.

In open-loop evaluation on the robot validation set, normalized action MAE
decreases across the three scales, with a 1.55\% relative reduction from 2k
to 10k hours (Fig.~\ref{fig:scaling_mock}\,(a)).
The benefit also appears in
closed-loop execution: overall ID success rises from 81.1\% to 90.0\%, an
improvement of 8.9 percentage points, while task progress increases from
92.2\% to 96.0\% (Fig.~\ref{fig:scaling_mock}\,(b)).

Task success improves notably in cabinet retrieval, tabletop sweeping,
and drawer storage
(Fig.~\ref{fig:scaling_mock}\,(c)). In observed rollouts, the 10k model
opens cabinet doors and drawers more accurately and performs smoother,
more continuous sweeping motions than the 2k model.

\subsection{In-Distribution Comparison with Baselines}
\label{subsec:baselines_results}

How does \modelname{} compare with existing WAMs and VLAs on humanoid task
execution? We evaluate four WAMs, Cosmos3~\cite{agarwal2026cosmos},
DreamZero~\cite{ye2026world}, Fast-WAM~\cite{yuan2026fast}, and
Dit4dit~\cite{ma2026dit4dit}, and three VLAs,
$\Psi_0$~\cite{wei2026psi_0}, GR00T N1.7~\cite{bjorck2025gr00t,nvidia2026gr00tn17}, and
$\pi_{0.5}$~\cite{intelligence2025pi_}, under the shared protocol in
Section~\ref{subsec:exp_setup}. RTC follows each method's open-source
implementation.

\modelname{}-10k achieves the highest SR on all nine tasks
(Table~\ref{tab:baselines_id}). Its overall SR of 90.0\% exceeds the strongest
WAM baseline, Cosmos3, by 42.2 percentage points and the strongest VLA
baseline, $\Psi_0$, by 44.4 points. Task progress also leads at 96.0\%.
The largest margins over the best baseline for each task occur in cabinet
retrieval and storing bottles in drawers, both at 60 percentage points.

Across multiple baselines, we repeatedly observed imprecise manipulation,
unstable motion, and stalls. In contrast, \modelname{} completes multi-stage
tasks more reliably.


\subsection{Generalization to New Conditions and Skill Compositions}
\label{subsec:generalization_results}

Our generalization benchmark covers changed task conditions (L1) and
unseen skill compositions (L2), illustrated in
Fig.~\ref{fig:generalization_rollouts}.

\subsubsection{L1: seen-task generalization}
Can learned tasks transfer to new positions, objects, and backgrounds~\cite{li20253ds,li2025crayonrobo,li2024self,heng2025imagine2act}?
L1 evaluates six conditions: changing laundry-basket and chair positions;
replacing pillows with a green pillow and a white toy, and shoes
with pink and white pairs; and moving pick-and-place to a lounge and
rubbish disposal to an office outside the training room.

\modelname{}-10k achieves the highest overall L1 SR and task progress among
the evaluated models, at 86.7\% and 93.9\%, respectively
(Fig.~\ref{fig:generalization_results}\,(a)). Its SR exceeds the strongest
external baseline, Cosmos3, by 51.7 percentage points.

Unlike baselines that often follow ID-like trajectories, \modelname{}
adapts across all three L1 categories. Under position changes in clothes
collection, it walks toward a laundry basket positioned at a previously
unseen angle. Under object changes in pillow arrangement, it brings both
hands farther inward to securely grasp a narrower white toy. Under
background changes in pick-and-place and rubbish disposal, it successfully
executes tasks in unfamiliar environments.

\subsubsection{L2: compositional generalization}
Can separately learned skills be composed into unseen task sequences?
L2 evaluates four compositions of skills from two or three robot
post-training tasks, using manipulated objects unseen in the robot
demonstrations:

\noindent\textbf{Pack chips:} combine horizontal grasping from drawer
storage with container placement from pick and place.\par

\noindent\textbf{Collect clothes:} combine kneeling from shoe retrieval
with cloth handling and basket placement from clothes collection.\par

\noindent\textbf{Organize medicine:} combine cabinet opening and retrieval
with container placement from pick and place.\par

\noindent\textbf{Discard a bottle:} combine cabinet opening and retrieval,
lateral bottle grasping from drawer storage, and pedal-operated disposal
from rubbish disposal.\par

\modelname{}-10k achieves the highest L2 SR and task progress, at 72.5\%
and 84.6\%, respectively (Fig.~\ref{fig:generalization_results}\,(b)),
compared with 7.5\% and 34.6\% for the strongest external baseline,
DreamZero.

Baselines tend to follow familiar task trajectories rather than recombine
skills for the new instruction and visual context. In chip packing, they
repeat the vertical pick-and-place grasp instead of grasping the
cylindrical container horizontally. They also revert to shoe-hooking after
kneeling to collect clothes, or continue toward the table instead of
stepping on the trash-bin pedal when discarding a bottle. In contrast,
\modelname{} more reliably combines learned skills into the requested
task sequences.

Across L1 and L2, latent-action pretraining outperforms action-free and
hand-pose in both SR and task progress at the same 2k-hour
scale. Both metrics improve further as latent-action pretraining scales
to 5k and 10k hours.

\FloatBarrier
\subsection{Routed-Attention Ablation}
\label{subsec:routing_results}

Does mixed-routing training improve task performance while enabling faster
\actiononly{} inference? To avoid bias from the $p=0.5$ routing used during
egocentric pretraining, we initialize all ablations directly from Wan2.1
and post-train on the same nine-task robot dataset for the same number of
updates, using $p\in\{0,0.5,1\}$. RTC is enabled for \actiononly{} inference
and disabled for \jointmode{} inference.

\makeatletter
\if@firstcolumn\suppressfloats[t]\fi
\makeatother
\begin{table}[t]
\centering
\caption{\DISCUSS{\textbf{Routed-attention ablation.}
Overall ID SR and progress (\%). $p$ is the training joint-route
probability; highlighted rows share a checkpoint.}}
\label{tab:routing_id}
\begingroup
\paperTableStyle
\normalsize
\makebox[\columnwidth][c]{%
\begin{tabular}{
  >{\centering\arraybackslash}m{\dimexpr .19\columnwidth-2\tabcolsep\relax}
  >{\centering\arraybackslash}m{\dimexpr .31\columnwidth-2\tabcolsep\relax}
  >{\columncolor{paperTableSR!45}\centering\arraybackslash}m{\dimexpr .20\columnwidth-2\tabcolsep\relax}
  >{\columncolor{paperTableProgress!45}\centering\arraybackslash}m{\dimexpr .30\columnwidth-2\tabcolsep\relax}}
\toprule
\cellcolor{paperTableHeader}\textbf{Train $p$} &
\cellcolor{paperTableHeader}\textbf{Inference} &
\cellcolor{paperTableSR}\textcolor{paperTableSRInk}{\textbf{SR (\%)}} &
\cellcolor{paperTableProgress}\textcolor{paperTableProgressInk}{\textbf{Progress (\%)}} \\
\midrule
0   & \actiononly{} & \textcolor{paperTableSRInk}{25.6} & \textcolor{paperTableProgressInk}{60.8} \\
\cellcolor{paperTableHighlight}0.5 & \cellcolor{paperTableHighlight}\actiononly{} & \textcolor{paperTableSRInk}{\textbf{40.0}} & \textcolor{paperTableProgressInk}{\textbf{71.8}} \\
\cellcolor{paperTableHighlight}0.5 & \cellcolor{paperTableHighlight}\jointmode{}  & \textcolor{paperTableSRInk}{38.9} & \textcolor{paperTableProgressInk}{68.9} \\
1   & \jointmode{}  & \textcolor{paperTableSRInk}{31.1} & \textcolor{paperTableProgressInk}{65.1} \\
\bottomrule
\end{tabular}}\par
\paperTableReset
\endgroup
\end{table}

Mixed-routing training improves both inference modes over their fixed-route
counterparts, increasing SR by 14.4 percentage points for \actiononly{}
and 7.8 points for \jointmode{} inference (Table~\ref{tab:routing_id}).

With the same mixed-routing checkpoint, \actiononly{} achieves similar SR
to \jointmode{} inference (40.0\% versus 38.9\%), with no observed decrease
in aggregate task progress. For latency measurements on an RTX 5090 with
otherwise identical settings, it reduces mean server-side latency from
751\,ms to 260\,ms, a $2.9\times$ speedup
(Appendix~\ref{subsubsec:appendix_acceleration}). We therefore adopt
mixed-routing training with \actiononly{} inference as our default.

\FloatBarrier
\section{Conclusion}
\label{sec:conclusion}

We presented \modelname{}, a humanoid world-action foundation model that combines latent-action pretraining with routed attention. Evaluations on our benchmark show stronger transfer from latent-action pretraining across demonstrated tasks, changed conditions, and unseen skill compositions, with further gains from more human video. Our ID ablation supports mixed-routing training with action-only deployment, combining higher success than fixed-route training with lower inference cost than joint inference. With FP8 quantization and real-time chunking, the 16B-parameter policy runs on a single RTX 5090 with $\sim$260\,ms latency and continuous 30\,Hz whole-body action execution.

Our findings are limited to a humanoid with Dex3-1 hands and require validation across other embodiments and hand morphologies. Resource constraints also limit the scale of our real-robot data and evaluation.

\section*{Acknowledgments}
We thank WorldEngine AI for data resources and technical support, and Jiawei Yang
for helpful discussions on pretraining and the manuscript.

\raggedbottom
\balance
\bibliographystyle{IEEEtran}
\bibliography{main,Config/bibliography_control}

\begin{thebibliography}{10}
\providecommand{\url}[1]{#1}
\csname url@samestyle\endcsname
\providecommand{\newblock}{\relax}
\providecommand{\bibinfo}[2]{#2}
\providecommand{\BIBentrySTDinterwordspacing}{\spaceskip=0pt\relax}
\providecommand{\BIBentryALTinterwordstretchfactor}{4}
\providecommand{\BIBentryALTinterwordspacing}{\spaceskip=\fontdimen2\font plus
\BIBentryALTinterwordstretchfactor\fontdimen3\font minus \fontdimen4\font\relax}
\providecommand{\BIBforeignlanguage}[2]{{%
\expandafter\ifx\csname l@#1\endcsname\relax
\typeout{** WARNING: IEEEtran.bst: No hyphenation pattern has been}%
\typeout{** loaded for the language `#1'. Using the pattern for}%
\typeout{** the default language instead.}%
\else
\language=\csname l@#1\endcsname
\fi
#2}}
\providecommand{\BIBdecl}{\relax}
\BIBdecl

\bibitem{wei2026simple}
S.~Wei \emph{et~al.}, ``{SIMPLE}: Simulation-based policy learning and evaluation for humanoid loco-manipulation,'' 2026, arXiv:2606.08278.

\bibitem{ye2026world}
S.~Ye \emph{et~al.}, ``World action models are zero-shot policies,'' 2026, arXiv:2602.15922.

\bibitem{li2026causal}
L.~Li \emph{et~al.}, ``Causal world modeling for robot control,'' 2026, arXiv:2601.21998.

\bibitem{zhao2025humanoid}
Z.~Zhao \emph{et~al.}, ``{Humanoid Everyday}: A comprehensive robotic dataset for open-world humanoid manipulation,'' 2025, arXiv:2510.08807.

\bibitem{heng2026humdex}
L.~Heng, Y.~Tang, J.~Xu, H.~Bao, D.~Huang, and Y.~Wang, ``{HumDex}: Humanoid dexterous manipulation made easy,'' 2026, arXiv:2603.12260.

\bibitem{hoque2505egodex}
R.~Hoque, P.~Huang, D.~J. Yoon, M.~Sivapurapu, and J.~Zhang, ``{EgoDex}: Learning dexterous manipulation from large-scale egocentric video,'' 2025, arXiv:2505.11709.

\bibitem{zheng2602egoscale}
R.~Zheng \emph{et~al.}, ``{EgoScale}: Scaling dexterous manipulation with diverse egocentric human data,'' 2026, arXiv:2602.16710.

\bibitem{wei2026psi_0}
S.~Wei \emph{et~al.}, ``{$\Psi_0$}: An open foundation model towards universal humanoid loco-manipulation,'' 2026, arXiv:2603.12263.

\bibitem{yang2025egovla}
R.~Yang \emph{et~al.}, ``Egovla: Learning vision-language-action models from egocentric human videos,'' 2025, arXiv:2507.12440.

\bibitem{ye2025latent}
S.~Ye \emph{et~al.}, ``Latent action pretraining from videos,'' in \emph{Int. Conf. Learn. Represent. (ICLR)}, vol. 2025, 2025, pp. 28\,213--28\,239.

\bibitem{bruce2024genie}
J.~Bruce \emph{et~al.}, ``Genie: Generative interactive environments,'' in \emph{41st Int. Conf. Mach. Learn. (ICML)}, 2024.

\bibitem{gao2026dreamdojo}
S.~Gao \emph{et~al.}, ``Dreamdojo: A generalist robot world model from large-scale human videos,'' 2026, arXiv:2602.06949.

\bibitem{bi2026motus}
H.~Bi \emph{et~al.}, ``Motus: A unified latent action world model,'' in \emph{Proc. IEEE/CVF Conf. Comput. Vis. Pattern Recognit. (CVPR)}, 2026, pp. 35\,101--35\,113.

\bibitem{zhang2026mole}
R.~Zhang \emph{et~al.}, ``{MoLe-VLA}: Dynamic layer-skipping vision language action model via mixture-of-layers for efficient robot manipulation,'' in \emph{Proc. AAAI Conf. Artif. Intell.}, vol.~40, no.~22, 2026, pp. 18\,764--18\,772.

\bibitem{yuan2026fast}
T.~Yuan, Z.~Dong, Y.~Liu, and H.~Zhao, ``Fast-wam: Do world action models need test-time future imagination?'' 2026, arXiv:2603.16666.

\bibitem{ye2026gigaworld}
A.~Ye \emph{et~al.}, ``Gigaworld-policy: An efficient action-centered world--action model,'' 2026, arXiv:2603.17240.

\bibitem{black2026real}
K.~Black, M.~Galliker, and S.~Levine, ``Real-time execution of action chunking flow policies,'' in \emph{Adv. Neural Inf. Process. Syst.}, vol.~38, 2025, pp. 33\,383--33\,407.

\bibitem{heng2025vitacformer}
L.~Heng, H.~Geng, K.~Zhang, P.~Abbeel, and J.~Malik, ``{ViTacFormer}: Learning cross-modal representation for visuo-tactile dexterous manipulation,'' 2025, arXiv:2506.15953.

\bibitem{heng2025rwor}
L.~Heng \emph{et~al.}, ``{RwoR}: Generating robot demonstrations from human hand collection for policy learning without robot,'' in \emph{IEEE/RSJ Int. Conf. Intell. Robots Syst. (IROS)}, 2025, pp. 13\,544--13\,551.

\bibitem{yuan2026spatialumidreamscalingworldaction}
\BIBentryALTinterwordspacing
W.~Yuan \emph{et~al.}, ``{Spatial-UMI-Dream}: Scaling world action models with metric geometry for {UMI} manipulation,'' 2026. [Online]. Available: \url{https://arxiv.org/abs/2611.07229}
\BIBentrySTDinterwordspacing

\bibitem{wan2025wan}
{Team Wan} \emph{et~al.}, ``Wan: Open and advanced large-scale video generative models,'' 2025, arXiv:2503.20314.

\bibitem{chung2023unimax}
H.~W. Chung \emph{et~al.}, ``Unimax: Fairer and more effective language sampling for large-scale multilingual pretraining,'' 2023, arXiv:2304.09151.

\bibitem{radford2021learning}
A.~Radford \emph{et~al.}, ``Learning transferable visual models from natural language supervision,'' in \emph{Int. Conf. Mach. Learn. (ICML)}.\hskip 1em plus 0.5em minus 0.4em\relax PmLR, 2021, pp. 8748--8763.

\bibitem{lipman2022flow}
Y.~Lipman, R.~T. Chen, H.~Ben-Hamu, M.~Nickel, and M.~Le, ``Flow matching for generative modeling,'' 2022, arXiv:2210.02747.

\bibitem{punamiya2026egoverse}
R.~Punamiya \emph{et~al.}, ``Egoverse: An egocentric human dataset for robot learning from around the world,'' 2026, arXiv:2604.07607.

\bibitem{zhou2019continuity}
Y.~Zhou, C.~Barnes, J.~Lu, J.~Yang, and H.~Li, ``On the continuity of rotation representations in neural networks,'' in \emph{2019 IEEE/CVF Conf. Comput. Vis. Pattern Recognit. (CVPR)}.\hskip 1em plus 0.5em minus 0.4em\relax IEEE, 2019, pp. 5738--5746.

\bibitem{luo2026sonic}
Z.~Luo \emph{et~al.}, ``Sonic: Supersizing motion tracking for natural humanoid whole-body control,'' \emph{Science Robotics}, vol.~11, no. 117, p. eaed4592, 2026.

\bibitem{ho2022classifier}
J.~Ho and T.~Salimans, ``Classifier-free diffusion guidance,'' 2022, arXiv:2207.12598.

\bibitem{song2023pseudoinverse}
J.~Song, A.~Vahdat, M.~Mardani, and J.~Kautz, ``Pseudoinverse-guided diffusion models for inverse problems,'' in \emph{Int. Conf. Learn. Represent. (ICLR)}, 2023.

\bibitem{ze2025twist2}
Y.~Ze \emph{et~al.}, ``Twist2: Scalable, portable, and holistic humanoid data collection system,'' 2025, arXiv:2511.02832.

\bibitem{agarwal2026cosmos}
N.~Agarwal \emph{et~al.}, ``Cosmos 3: Omnimodal world models for physical ai,'' 2026, arXiv:2606.02800.

\bibitem{ma2026dit4dit}
T.~Ma \emph{et~al.}, ``Dit4dit: Jointly modeling video dynamics and actions for generalizable robot control,'' 2026, arXiv:2603.10448.

\bibitem{nvidia2026gr00tn17}
{NVIDIA}, ``{NVIDIA Isaac GR00T N1.7}: Model card,'' \url{https://huggingface.co/nvidia/GR00T-N1.7-3B}, 2026, accessed: Nov. 2, 2026.

\bibitem{intelligence2025pi_}
{Physical Intelligence} \emph{et~al.}, ``{$\pi_{0.5}$}: a vision-language-action model with open-world generalization,'' 2025, arXiv:2504.16054.

\bibitem{bjorck2025gr00t}
J.~Bjorck \emph{et~al.}, ``Gr00t n1: An open foundation model for generalist humanoid robots,'' 2025, arXiv:2503.14734.

\bibitem{li20253ds}
X.~Li \emph{et~al.}, ``{3DS-VLA}: A {3D} spatial-aware vision language action model for robust multi-task manipulation,'' in \emph{Conf. Robot Learn. (CoRL)}, ser. Proceedings of Machine Learning Research, vol. 305, 2025, pp. 2344--2359.

\bibitem{li2025crayonrobo}
------, ``{CrayonRobo}: Object-centric prompt-driven vision-language-action model for robotic manipulation,'' 2025, arXiv:2505.02166.

\bibitem{li2024self}
C.~Li \emph{et~al.}, ``A self-correcting vision-language-action model for fast and slow system manipulation,'' 2024, arXiv:2405.17418.

\bibitem{heng2025imagine2act}
L.~Heng \emph{et~al.}, ``{Imagine2Act}: Leveraging object-action motion consistency from imagined goals for robotic manipulation,'' 2025, arXiv:2509.17125.

\bibitem{zhao2023unipc}
W.~Zhao, L.~Bai, Y.~Rao, J.~Zhou, and J.~Lu, ``{UniPC}: A unified predictor-corrector framework for fast sampling of diffusion models,'' in \emph{Adv. Neural Inf. Process. Syst.}, vol.~36, 2023, pp. 49\,842--49\,869.

\end{thebibliography}

\clearpage
\nobalance
\clearpage
\appendices
\hypersetup{pdfview=FitH}
\etocdepthtag.toc{appendix}
\appendixcontents

\section{Pretraining Data and Targets}
\label{sec:appendix_pretraining}

\subsection{Pretraining Datasets}
\label{subsec:appendix_pretraining_datasets}

\subsubsection{EgoDex}
\label{subsubsec:appendix_egodex}
EgoDex~\cite{hoque2505egodex} contributes $338{,}234$ ARKit-captured 30\,Hz episodes.
We discard episodes with fewer than 50 frames ($12{,}456$ episodes; $3.7\%$).
Differences between hand-pose and latent-action processing lead to slightly
different frame counts (Table~\ref{tab:egodex_processed}); details follow below.

\begin{table}[h]
    \centering
    \caption{EgoDex dataset statistics before and after preprocessing.}
    \label{tab:egodex_processed}
    \resizebox{\columnwidth}{!}{%
    \begin{tabular}{llccc}
    \hline
    & \textbf{Action} & \textbf{Episodes} & \textbf{Frames} & \textbf{Hours} \\
    \hline
    Raw & -- & 338,234 & 89,580,126 & 829.4 \\
    \hline
    Processed & Hand pose & 325,778 & 89,062,283 & 824.7 \\
    Processed & Latent & 325,778 & 88,736,505 & 821.6 \\
    \hline
    \end{tabular}}
\end{table}

\subsubsection{EgoVerse}
\label{subsubsec:appendix_egoverse}
EgoVerse~\cite{punamiya2026egoverse} aggregates four capture sources, summarized
in Table~\ref{tab:pretraining_datasets}.

\begin{table}[h]
    \centering
    \caption{EgoVerse dataset breakdown by data source.}
    \label{tab:pretraining_datasets}
    \resizebox{\columnwidth}{!}{%
    \begin{tabular}{lccc}
    \hline
    \textbf{Source} & \textbf{Episodes} & \textbf{Frames} & \textbf{Hours} \\
    \hline
    MECKA (bimanual)                         & 41,612          & 89,233,982          & 826.2  \\
    Aria (bimanual + left\_arm + right\_arm) &  2,420          & 11,240,739          & 104.1  \\
    Scale                                    & 17,090          & 23,389,757          & 216.6  \\
    Eva (bimanual + right\_arm)              &  3,031          &  3,342,095          &  30.9  \\
    \hline
    \textbf{Total}                           & \textbf{64,153} & \textbf{127,206,573} & \textbf{1177.8} \\
    \hline
    \end{tabular}}
    \end{table}

\appendixparagraph{Episode filtering}
(1) \textbf{Eva source}: hand-pose supervision excludes Eva because it lacks
hand tracking. Latent-action and action-free pretraining use the same episode
set, including valid Eva episodes.
(2) \textbf{Debug/test recordings}: MECKA episodes with
\texttt{task\_text="debug"}, Aria episodes with \texttt{task\_text} set to
``N/A'' or ``test''. (3) \textbf{Short episodes}: anything below 50 frames
(${\sim}$1.7\,s at 30\,Hz).
Table~\ref{tab:egoverse_filtering} reports what each filter removes, and
Table~\ref{tab:egoverse_processed} the resulting dataset. Latent-action extraction
drops each episode's final frame because a latent code requires an adjacent pair.

\begin{table}[h]
    \centering
    \caption{EgoVerse episodes removed during preprocessing. Eva source removal
    applies to hand-pose supervision. Removal counts overlap.}
    \label{tab:egoverse_filtering}
    \begin{tabular}{lccc}
    \hline
    \textbf{Reason} & \textbf{Episodes} & \textbf{Frames} & \textbf{Hours} \\
    \hline
    Eva source (\textit{no hand tracking})      & 3,031 & 3,342,095 &     30.9 \\
    MECKA debug recordings        & 7,014 & 1,220,439 &     11.3 \\
    Aria N/A annotation           &     2 &     6,539 &      0.1 \\
    Aria test recording           &     1 &       206 & $<$0.1 \\
    Eva test recording            &     1 &       405 & $<$0.1 \\
    MECKA short clips (also debug) & 2 &        30 & $<$0.1 \\
    Eva short clips   & 1 &        45 & $<$0.1 \\
    \hline
    \end{tabular}
\end{table}

\begin{table}[h]
    \centering
    \caption{EgoVerse dataset after preprocessing, grouped by resolution subset and action representation.}
    \label{tab:egoverse_processed}
    \resizebox{\columnwidth}{!}{%
    \begin{tabular}{lllccc}
    \hline
    & \textbf{Source} & \textbf{Action} & \textbf{Episodes} & \textbf{Frames} & \textbf{Hours} \\
    \hline
    360p & MECKA & Hand pose  & 34,598 & 88,013,543 & 814.9 \\
    480p & Aria + Scale & Hand pose  & 19,507 & 34,623,751 & 320.6 \\
    \hline
    \multicolumn{3}{l}{\textbf{Hand pose total}} &
    \textbf{54,105} & \textbf{122,637,294} & \textbf{1135.5} \\
    \hline
    360p & MECKA & Latent & 34,598 & 87,978,945 & 814.6 \\
    480p & Aria + Scale + Eva & Latent & 22,536 & 37,942,860 & 351.3 \\
    \hline
    \multicolumn{3}{l}{\textbf{Latent total}} &
    \textbf{57,134} & \textbf{125,921,805} & \textbf{1165.9} \\
    \hline
    \end{tabular}}
\end{table}

\appendixparagraph{Instruction enrichment}
The Scale source stores terse task descriptions (e.g.\ ``Sort utensils'') but
also carries step-level narration. We concatenate the two, producing fuller
instructions.

\subsubsection{EgoWE}
\label{subsubsec:appendix_dataname}
\dataname{} comprises approximately 8{,}050 hours of egocentric human video,
with 96{,}480 clips from 17{,}564 recording sessions. It covers assembly,
handicrafts, packaging and labeling, object sorting, household cleaning, and
food preparation across domestic, retail, workshop, and factory settings.
Each clip is paired with a segment-level English caption, yielding
89{,}889 distinct caption strings.

We use a single RGB view with a source resolution of $1280{\times}720$.
After alignment with adjacent-frame latent-action targets, \dataname{} contains
869{,}375{,}293 training frames, corresponding to 8{,}049.8 hours at 30\,Hz
(Table~\ref{tab:corpus_ladder}).

\subsection{Latent-Action Pretraining Data Scales}
\label{subsec:appendix_data_scales}
Table~\ref{tab:corpus_ladder} summarizes the three latent-action pretraining data scales.
\begin{table}[h]
\centering
\caption{\textbf{Latent-action pretraining data scales.} The \dataname{} subsets are
nested with matched stratum proportions. The EgoDex\,+\,EgoVerse base is
identical in all three. Durations are computed from processed frame counts at 30\,Hz, after
dropping the final frame of each episode for adjacent-frame latent extraction.}
\label{tab:corpus_ladder}
\resizebox{\columnwidth}{!}{%
\begin{tabular}{lrrrr}
\toprule
\textbf{Scale} & \textbf{Base frames} & \textbf{\dataname{} frames} & \textbf{Total frames} & \textbf{Hours} \\
\midrule
2k  & 214{,}658{,}310 & --              & 214{,}658{,}310   &  1{,}988 \\
5k  & 214{,}658{,}310 & 329{,}347{,}920 & 544{,}006{,}230   &  5{,}037 \\
10k & 214{,}658{,}310 & 869{,}375{,}293 & 1{,}084{,}033{,}603 & 10{,}037 \\
\bottomrule
\end{tabular}}
\end{table}

\subsection{Hand-Pose Targets}
\label{subsec:appendix_hand_targets}
EgoDex and EgoVerse store hand poses in different coordinate systems. We transform
EgoDex poses from the ARKit world frame to the camera frame, and EgoVerse poses
from the SLAM world frame to the head/device frame. Additional steps:
\begin{enumerate}
  \item \emph{Missing-hand zero padding.} When a hand's source keypoints are
  identically zero, we skip the coordinate transform and keep its output vector
  at zero to avoid spurious offsets.
  \item \emph{Position outlier removal.} If
  $\max(|\mathbf{p}|) > 2.0$\,m for any wrist or fingertip position component
  in a frame, that hand's 24-D vector is zeroed.
  \item \emph{Wrist convention alignment.} A per-source rotation aligns all wrist
  \texttt{rot6d} values~\cite{zhou2019continuity} to the EgoDex (ARKit) convention.
\end{enumerate}

\subsection{Latent-Action Targets}
\label{subsubsec:appendix_lam}
\DISCUSS{We use DreamDojo's~\cite{gao2026dreamdojo} released
\texttt{LAM\_400k.ckpt} checkpoint, keeping the LAM frozen as a feature
extractor for latent-action targets.}

\appendixparagraph{Architecture}
A 700M-parameter VAE built on the spatiotemporal transformer of
Genie~\cite{bruce2024genie}, with 24-block encoder and decoder:
\begin{equation}
\label{eq:lam}
\mathbf{a}_{\mathrm{lat}} = E_{\mathrm{LAM}}(I_t, I_{t+1}), \qquad
\hat{I}_{t+1} = D_{\mathrm{LAM}}(\mathbf{a}_{\mathrm{lat}}, I_t),
\end{equation}
where $E_{\mathrm{LAM}}$ maps a consecutive frame pair to
$\mathbf{a}_{\mathrm{lat}}\!\in\!\mathbb{R}^{32}$ and $D_{\mathrm{LAM}}$ reconstructs $I_{t+1}$
from $\mathbf{a}_{\mathrm{lat}}$ and~$I_t$. The released LAM was trained with a VAE
objective using $\beta = 10^{-6}$.

\appendixparagraph{Target extraction}
Frames are center-cropped to a 4:3 aspect ratio and resized to $320{\times}240$.
We extract the posterior mean from the frozen LAM in evaluation mode;
extraction uses stride~1 (adjacent frames at 30\,Hz). Episodes shorter than
50 frames are discarded and each episode's tail is dropped where a pair
cannot be formed.

\section{Model, Training, and Deployment}
\label{sec:appendix_exp}

\subsection{Model and Training}
\label{subsec:appendix_model}

\subsubsection{Architecture}
\label{subsubsec:appendix_ours}
The backbone is Wan2.1-I2V-14B-480P~\cite{wan2025wan}, with 40 DiT blocks,
model width 5120, and 40 attention heads. Trainable action and state encoders
map their inputs into the model dimension, with per-stream timestep modulation
for noise conditioning. A video head and an action decoder
map the shared features to flow velocities; state tokens provide conditioning
without a prediction head. Video is processed at $320{\times}176$. For a
33-frame training clip, the VAE compresses $8{\times}$ spatially and
$4{\times}$ temporally into nine latent frames;
a $1{\times}2{\times}2$ patchifier then produces 220 tokens per latent frame.
The latent sequence contains one reference frame followed by four two-frame
blocks, each aligned with one state token and 24 action tokens. Shorter
samples use fewer valid blocks; padding is excluded from the loss.

\appendixparagraph{Token layout and I2V conditioning}
Teacher-forced sequences are stored as
$[\text{clean video}]\Vert\allowbreak[\text{noisy video}]\Vert\allowbreak
[\text{action}]\Vert\allowbreak[\text{state}]$; logical temporal-block alignment is imposed by the
attention mask rather than by interleaving modalities~\cite{ye2026world}. For Wan I2V conditioning,
we VAE-encode a sequence containing the first frame followed by zero-filled future
frames. This encoding and a mask marking the observed frame are concatenated
with both clean and noisy video latents along the channel dimension. The CLIP~\cite{radford2021learning} image
embedding is prepended to the text context used by cross-attention.

\subsubsection{Training configuration}
\label{par:appendix_pretrain_config}
Table~\ref{tab:hyperparams} lists the hyperparameters for 10k-hour pretraining
and robot post-training.
\begin{table}[h]
\centering
\caption{\textbf{Training hyperparameters.} Both stages train every backbone
parameter; the VAE, text encoder, CLIP encoder and LAM stay frozen. The
pretraining column reports the 10k-hour run.}
\label{tab:hyperparams}
\resizebox{\columnwidth}{!}{%
\begin{tabular}{lcc}
\toprule
& \textbf{Pretraining} & \textbf{Post-training} \\
\midrule
Initialization      & Wan2.1-I2V-14B & pretrained \\
GPUs (H100 80GB)    & 152  & 8 \\
Per-device batch    & 4    & 4 \\
Global batch        & 608  & 32 \\
Steps               & 50{,}000 & 32{,}000 \\
Peak LR             & $6\times10^{-5}$ & $1\times10^{-5}$ \\
Schedule            & cosine & cosine \\
Warmup ratio        & 0.03 & 0.05 \\
Weight decay        & 0.01 & $1\times10^{-5}$ \\
Precision           & bf16 (tf32 matmul) & bf16 (tf32 matmul) \\
Sharding            & FSDP2 & DeepSpeed ZeRO-3 \\
Resolution          & $320\times176$ & $320\times176$ \\
Action horizon $H$  & 24 & 24 \\
Chunks per clip     & 4 & 4 \\
$\dim(\mathbf{a})$  & 32 (latent) & 80 \\
$\dim(\mathbf{s})$  & 1 (dummy) & 45 \\
Routing $p$         & 0.5 & 0.5 \\
\bottomrule
\end{tabular}}
\end{table}

\appendixparagraph{Timestep sampling}
For each future temporal block, the default configuration samples one uniform
timestep index shared by its two video latents; all action tokens in the
corresponding chunk inherit that index. The reference latent uses an
independently sampled index. Both losses use the scheduler's non-uniform
timestep weighting.

\appendixparagraph{Distributed training}
Each data-parallel rank independently samples one attention route per
microbatch. Using the same route on all GPUs in each training step led to
unstable training and substantial performance variation across checkpoints.
Human pretraining uses PyTorch FSDP2 for parameter and optimizer-state sharding;
robot post-training uses DeepSpeed ZeRO-3. We pad shorter sequences to a fixed
number of temporal blocks for batching and exclude padded video and action
positions from their respective losses. The routed mask also interacts with
compiled attention: the
\texttt{action\_attend\_to\_noisy\_video} flag flips between steps, causing the
compiler to specialize on it and record a second CUDA graph whose private memory
pool remains allocated, causing GPU out-of-memory errors in the 10k-hour
pretraining run. We therefore leave attention compilation off during
10k-hour pretraining (at ${\sim}$4\% step-time cost) and enable it at
inference where the flag is fixed.

\subsection{Inference and Deployment}
\label{subsubsec:appendix_inference}

\subsubsection{Autoregressive rollout}
Without RTC, the first call sends a single frame; the model encodes it with CLIP as the global
condition and with the VAE into one latent, seeds the KV cache, and denoises the
first chunk. Subsequent calls sample 4 frames at fixed offsets from the
24-frame execution buffer. We duplicate each frame and prepend a copy of the
first, giving nine VAE input frames. Of the three output latents, only the last
two are used to update the visual KV cache. The next chunk is denoised using this
cache and the current state~$\mathbf{s}_t$. After initialization, the non-RTC rollout advances the
generation-block start by two latent positions per call. Before the next
two-latent block would exceed the trained positions $0,\ldots,8$
($L_{\max}=9$), we reinitialize the visual KV cache from the most recent
observation.

\Needspace{4\baselineskip}
\subsubsection{Real-time chunking}

\appendixparagraph{Timing and delay estimation}
We predict $H=24$ actions at 30\,Hz and choose an execution stride of $S=12$
to leave a 12-step overlap, longer than the roughly eight control steps of our
${\sim}260$\,ms mean server-side inference latency~\cite{black2026real}.
The delay estimate $d$, measured in control steps, is updated online and clipped
to $1\leq d\leq\min(S,H-S)=12$. We estimate delays separately for ordinary and
cache-reset calls, using the maximum over the last 12 and 10 calls, respectively.
The initial estimates are 10 and 12 control steps.

\appendixparagraph{Overlap guidance}
Let $A^{\mathrm{prev}}$ be the previous normalized chunk. The overlap target is
$Y_j=A^{\mathrm{prev}}_{j+S}$ for $0\leq j<H-S$; the remaining entries have
zero guidance weight. At noise level $\sigma$, estimate the clean action as
$\hat A=X_\sigma-\sigma v_\theta$ and modify the velocity by
\begin{equation}
\label{eq:rtc_guidance}
v_{\mathrm{RTC}}=v_\theta-g(\sigma)\,W\odot(Y-\hat A),
\end{equation}
where $W$ weights action positions and $g(\sigma)$ sets the guidance strength
at each denoising step. For $0<\sigma<1$,
\begin{equation}
g(\sigma)=\min\!\left(g_{\max},
\frac{\sigma^2+(1-\sigma)^2}{\sigma(1-\sigma)}\right).
\end{equation}
We use $g_{\max}=5$ and set $g(1)=5$ to handle the singular coefficient.
The exponential mask uses $W_j=1$ for $j<d$, $W_j=0$ for
$j\geq H-S$, and
$W_j=c_j(e^{c_j}-1)/(e-1)$ otherwise, where
$c_j=(H-S-j)/(H-S-d+1)$. This is an identity-Jacobian approximation to
pseudo-inverse guidance~\cite{song2023pseudoinverse}, not hard clamping of the predicted prefix.
Guidance is skipped for the first chunk, which has no previous prediction.

\appendixparagraph{Visual KV-cache updates}
We use stride-one KV updates: each 12-action execution
window adds one observed latent to the cache ($1+1+1+\cdots$), while the policy
still predicts 24 actions per replan. For new frames $I_1,I_2$, the VAE receives
$[I_1,I_1,I_1,I_2,I_2]$: two copies of each frame plus a prepended boundary
frame. Of the two output latents, only the last is used to update the KV cache;
the non-RTC path uses the last two of three.
Training uses two-latent blocks, so this changes the block structure and
video--action positional alignment. In the stride-one path, the visual cache
is reinitialized when the next block would start at latent position 8, since
the retained two-latent block layout would otherwise extend beyond the
trained positions $0,\ldots,8$. We retain the previous action chunk across
these cache-window resets for overlap guidance.

\subsubsection{Acceleration and quantization}
\label{subsubsec:appendix_acceleration}

\appendixparagraph{Denoising token count}
At $320{\times}176$ resolution, spatial VAE compression by 8 and a
$2{\times}2$ spatial patch produce $(320/16)(176/16)=220$ tokens per video
latent. A joint denoising pass therefore processes $2(220)+24+1=465$ tokens;
an action-only pass processes $24+1=25$. The 94.6\% reduction concerns tokens
updated through the DiT per pass. Cached observation keys and values remain
available to attention, and observation encoding is performed separately.

\appendixparagraph{CFG-free action-only inference}
Joint denoising uses classifier-free guidance~\cite{ho2022classifier}, with
conditional and unconditional DiT passes at each selected step.
Guidance is applied to the video
velocity only; the action velocity always uses the conditional prediction alone.
In \actiononly{} mode no video is integrated, so the unconditional branch has no
consumer and is dropped together with its text encoding, KV cache and DiT forward
pass.

\appendixparagraph{Denoising schedule}
The UniPC scheduler~\cite{zhao2023unipc} performs 16 solver updates per action chunk.
With \texttt{NUM\_DIT\_STEPS=4}, we evaluate the DiT at four selected denoising
steps (updates 0, 1, 7, and 12) and reuse the latest predicted velocity for
the remaining updates.

\appendixparagraph{Quantization}
The DiT is quantized layer-wise during loading: linear layers inside the
transformer blocks use FP8 E4M3 with dynamic per-tensor activation scaling.
Patch embeddings, output heads, normalization, and attention kernels retain
their original precision. The text encoder's transformer linear weights use
FP8 weight-only quantization; its token embedding uses symmetric INT8 storage
with a scale per vocabulary entry. Self-attention keys and values are stored
in FP8 E4M3 with per-head scales and dequantized to bf16 for attention;
cross-attention caches remain in bf16. Quantization runs block-by-block during
loading to limit the transient GPU-memory peak.
Together with blockwise loading, quantization reduces peak allocated GPU
memory by approximately 46\% relative to the BF16 baseline.

\appendixparagraph{Compilation and warmup}
Five modules are compiled under \texttt{reduce-overhead} mode: the joint and
action-only DiT paths, the text encoder, the CLIP encoder and the VAE encoder.
Since the KV cache grows per step and compiled execution specializes on its
shape, a one-time warmup walks the full autoregressive cycle for the selected
inference mode(s). Under
real-time chunking, every generation phase must also be pre-recorded. Without
this warmup, a previously unseen shape introduces a long compilation pause into
the command stream.
In the stride-one RTC path, text embeddings are computed on first use and
when the instruction changes, and reused across subsequent calls, including
visual KV-cache resets.

\appendixparagraph{Inference latency}
We measure both modes on an RTX 5090 with identical settings, including
quantization and \texttt{NUM\_DIT\_STEPS=4}; only the inference mode differs.
Server-side timing includes denoising, KV-cache creation, text and image
encoding, and VAE processing. Mean latency is 260\,ms for action-only
inference and 751\,ms for joint inference, a $2.9\times$ speedup
(Section~\ref{subsec:routing_results}).

\section{Robot Data, Evaluation, and Results}
\label{sec:appendix_evaluation}
\label{sec:appendix_results}

\subsection{Robot Demonstration Dataset}
\label{subsec:appendix_finetuning}

\appendixparagraph{Environment and task coverage}
\DISCUSS{The robot dataset contains 5.07 hours of demonstrations across nine
household task families and 53 instruction-defined subtasks, with 5--10
demonstrations per subtask. Collection takes place in a furnished room with
a bed, a table, a kitchen island with drawers, a storage cabinet, a shoe rack,
a laundry basket, a chair, and a pedal-operated bin. The tasks combine
manipulation with standing, walking, turning, kneeling, and bimanual operation
(Fig.~\ref{fig:benchmark}).}

\appendixparagraph{Objects and spatial configurations}
Task families contain subtasks with different objects and operation
configurations. Clothes collection covers four garments, including single-
and two-garment collection; shoe arrangement covers four shoe pairs; and
table sweeping uses two brushes to sweep paper scraps, bottle caps, and
plastic pieces. Subtasks also involve different spatial relationships and
movement requirements, such as retrieving pillows from beside the bed or
kitchen island and placing them at the head of the bed, or pushing a chair
straight under the table versus turning it before pushing it in. During
collection, robot starting poses and object positions and orientations vary
within each task setting. Table~\ref{tab:task_suite} summarizes the subtask
counts and demonstration durations for each task family.

\begin{table}[t]
\centering
\caption{\DISCUSS{\textbf{Robot demonstration dataset.}
Subtasks are defined by distinct instructions. Durations are computed at
30\,Hz and rounded independently.}}
\label{tab:task_suite}
\DISCUSS{\begin{tabular}{@{}llrr@{}}
\toprule
& \textbf{Task} & \textbf{Subtasks} & \textbf{Hours} \\
\midrule
T1 & Pick and place     & 4 & 0.43 \\
T2 & Push chair         & 3 & 0.19 \\
T3 & Pillow to bed head & 8 & 1.36 \\
T4 & Clothes to basket  & 8 & 0.62 \\
T5 & Throw rubbish      & 8 & 0.28 \\
T6 & Shoes to bed foot  & 4 & 0.41 \\
T7 & Sweep table        & 6 & 0.71 \\
T8 & Cabinet retrieval  & 8 & 0.50 \\
T9 & Bottle to drawer   & 4 & 0.57 \\
\midrule
& \textbf{Total} & 53 & 5.07 \\
\bottomrule
\end{tabular}}
\end{table}

\appendixparagraph{Language instructions}
Each subtask instruction centers on an action verb and the manipulated object,
with target locations and whole-body movement requirements added as needed.
The verbs distinguish manipulation strategies: \textit{pick up} denotes a
top-down grasp, \textit{grasp} a lateral grasp, \textit{gather up} gathering
clothes, \textit{scoop up} lifting pillows from below, and \textit{hook}
hooking shoes. Phrases such as \textit{kneel down} additionally specify
whole-body actions.

\appendixparagraph{Demonstration collection}
We collect demonstrations using a SONIC-based whole-body teleoperation
system~\cite{luo2026sonic}. Most demonstrations are collected using PICO for
human motion capture, while a smaller subset uses SlimeVR following
HumDex~\cite{heng2026humdex}. The tracked
motion is converted into motion references for SONIC, whose motion encoder
produces latent body commands and whose tracking controller executes them on
the G1 using robot-state feedback. PICO controller inputs control finger
opening and closing, while the robot neck follows the operator's head
orientation.

We record head-camera RGB observations, measured robot proprioception, and
action commands at 30\,Hz. Body-action supervision comes from the SONIC encoder
outputs recorded during teleoperation; hand and neck supervision uses the
corresponding joint-position commands. Each demonstration is recorded as a
continuous task execution, and failed demonstrations are discarded in their
entirety. Collection involves one teleoperator and one assistant who controls
recording and resets the robot between demonstrations.

\subsection{Evaluation Protocol}
\label{subsec:appendix_roomgen}

\appendixparagraph{Shared execution protocol}
Both L1 and L2 use the ID checkpoints without additional training.
Before each trial, the robot is manually reset and the objects are positioned
for the task. Starting positions and orientations vary across trials within
each task or condition, with corresponding configurations matched across
models. The robot may retry autonomously during execution. A trial is
terminated when the on-site evaluator judges that the robot cannot continue;
subsequent uncompleted stages receive zero credit.

\appendixparagraph{In-distribution evaluation}
ID evaluation covers the nine task families in the robot demonstration data.
We conduct ten trials per task family, distributed as evenly as possible
across its instruction-defined subtasks, for a total of 90 trials per model.

\appendixparagraph{L1: seen-task generalization}
L1 evaluates adaptation to changes in positions, objects, and backgrounds
while preserving task goals and operation requirements. Position
generalization changes laundry-basket and chair locations in clothes
collection and chair pushing. Object generalization uses instances absent
from the robot demonstration data in pillow and shoe arrangement.
Background generalization moves pick-and-place and rubbish disposal to a
lounge and an office, respectively. Each of the six conditions has ten
trials, totaling 60 trials per model. Table~\ref{tab:appendix_l1_settings}
provides the specific settings and trial allocation.

\appendixparagraph{L2: compositional generalization}
L2 evaluates whether learned skills can be composed into unseen tasks.
Table~\ref{tab:appendix_l2_compositions} lists the execution requirements
and training sources for four compositions, each involving two or three
training tasks. These compositions change not only the manipulated objects
but also the transitions between skills. For example, clothes collection
requires gathering clothes after kneeling, rather than continuing with the
shoe-hooking action learned during training. Medicine organization and
bottle disposal share cabinet access and retrieval, but then transition to
container placement and pedal-operated disposal, respectively. The robot
must therefore organize its actions according to the instruction and
current scene rather than replay a complete training-task trajectory.

All manipulated objects are absent from the robot demonstration data.
Each task has ten trials, totaling 40 trials per model.

\appendixparagraph{Stage completion and scoring}
\DISCUSS{Table~\ref{tab:appendix_scoring_stages} lists the stages used to
compute task progress. Each stage is recorded as 1 if completed and 0
otherwise. Task progress is the fraction of stages completed, and a trial
succeeds only when all stages are completed. L1 uses the stage definitions
of the corresponding ID tasks; L2 stages follow each composed task's
execution sequence.}

\subsection{Complete Evaluation Results}
\label{subsec:appendix_complete_results}
\DISCUSS{Tables~\ref{tab:progress_id} and~\ref{tab:progress_generalization}
report per-task SR and progress, with averages, for ID and L1/L2, respectively.
The ID table covers external baselines, pretraining objectives, data scales,
and attention-routing configurations; the L1/L2 table includes all models
evaluated for generalization.}
\makeatletter
\setlength{\@fpsep}{\floatsep}
\setlength{\@dblfpsep}{\dblfloatsep}
\makeatother
\begin{table*}[p]
\centering
\begin{minipage}[t][0.96\textheight][s]{\textwidth}
\centering
\paperFloatContent{table}{Tabs/appendix_l1_settings}
\vfill
\paperFloatContent{table}{Tabs/appendix_l2_compositions}
\vfill
\paperFloatContent{table}{Tabs/appendix_scoring_stages}
\vfill
\vfill
\nointerlineskip\null
\end{minipage}
\end{table*}

\begin{table*}[tp]
\centering
\caption{\textbf{Complete in-distribution results (\%).} Each task has ten trials ($N{=}90$ per configuration); averages weight the nine tasks equally. Wan base denotes $p{=}0.5$ with action-only inference. Bold indicates the best value for each metric in each column, including ties.}
\label{tab:progress_id}
\begingroup
\paperTableStyle
\newcommand{\appendixResultContent}{%
\begin{tabular}{*{12}{c}}
\toprule
\rowcolor{paperTableHeader}
\textbf{Method} & \textbf{Metric} & \textbf{PnP} & \textbf{Chair} & \textbf{Pillow} & \textbf{Clothes} & \textbf{Rubbish} & \textbf{Shoes} & \textbf{Sweep} & \textbf{Cabinet} & \textbf{Drawer} & \textbf{Avg.} \\
\midrule
\multirow{2}{*}{Cosmos3} & \cellcolor{paperTableSR}\textcolor{paperTableSRInk}{SR} & 80 & 70 & 50 & 60 & 70 & 30 & 30 & 30 & 10 & \cellcolor{paperTableSR!45}\textcolor{paperTableSRInk}{47.8} \\
 & \cellcolor{paperTableProgress}\textcolor{paperTableProgressInk}{Prog.} & 86.7 & 76.7 & 84.0 & 80.0 & 87.5 & 66.7 & 70.0 & 65.0 & 52.0 & \cellcolor{paperTableProgress!45}\textcolor{paperTableProgressInk}{74.3} \\
\cmidrule(lr){1-12}
\multirow{2}{*}{DreamZero} & \cellcolor{paperTableSR}\textcolor{paperTableSRInk}{SR} & 70 & 70 & 10 & 70 & 30 & 10 & 0 & 20 & 20 & \cellcolor{paperTableSR!45}\textcolor{paperTableSRInk}{33.3} \\
 & \cellcolor{paperTableProgress}\textcolor{paperTableProgressInk}{Prog.} & 83.3 & 83.3 & 60.0 & 92.5 & 60.0 & 46.7 & 35.0 & 58.3 & 52.0 & \cellcolor{paperTableProgress!45}\textcolor{paperTableProgressInk}{63.5} \\
\cmidrule(lr){1-12}
\multirow{2}{*}{Fast-WAM} & \cellcolor{paperTableSR}\textcolor{paperTableSRInk}{SR} & 60 & 30 & 0 & 40 & 20 & 20 & 10 & 0 & 0 & \cellcolor{paperTableSR!45}\textcolor{paperTableSRInk}{20.0} \\
 & \cellcolor{paperTableProgress}\textcolor{paperTableProgressInk}{Prog.} & 76.7 & 56.7 & 60.0 & 65.0 & 60.0 & 53.3 & 47.5 & 46.7 & 42.0 & \cellcolor{paperTableProgress!45}\textcolor{paperTableProgressInk}{56.4} \\
\cmidrule(lr){1-12}
\multirow{2}{*}{Dit4dit} & \cellcolor{paperTableSR}\textcolor{paperTableSRInk}{SR} & 60 & 80 & 50 & 30 & 10 & 40 & 0 & 10 & 0 & \cellcolor{paperTableSR!45}\textcolor{paperTableSRInk}{31.1} \\
 & \cellcolor{paperTableProgress}\textcolor{paperTableProgressInk}{Prog.} & 76.7 & 83.3 & 76.0 & 70.0 & 52.5 & 70.0 & 40.0 & 71.7 & 46.0 & \cellcolor{paperTableProgress!45}\textcolor{paperTableProgressInk}{65.1} \\
\cmidrule(lr){1-12}
\multirow{2}{*}{$\Psi_0$} & \cellcolor{paperTableSR}\textcolor{paperTableSRInk}{SR} & 80 & 80 & 70 & 30 & 60 & 30 & 30 & 20 & 10 & \cellcolor{paperTableSR!45}\textcolor{paperTableSRInk}{45.6} \\
 & \cellcolor{paperTableProgress}\textcolor{paperTableProgressInk}{Prog.} & 86.7 & 90.0 & 84.0 & 75.0 & 80.0 & 60.0 & 62.5 & 55.0 & 44.0 & \cellcolor{paperTableProgress!45}\textcolor{paperTableProgressInk}{70.8} \\
\cmidrule(lr){1-12}
\multirow{2}{*}{GR00T N1.7} & \cellcolor{paperTableSR}\textcolor{paperTableSRInk}{SR} & 60 & 70 & 60 & 60 & 60 & 40 & 20 & 10 & 0 & \cellcolor{paperTableSR!45}\textcolor{paperTableSRInk}{42.2} \\
 & \cellcolor{paperTableProgress}\textcolor{paperTableProgressInk}{Prog.} & 76.7 & 76.7 & 84.0 & 90.0 & 77.5 & 70.0 & 50.0 & 56.7 & 36.0 & \cellcolor{paperTableProgress!45}\textcolor{paperTableProgressInk}{68.6} \\
\cmidrule(lr){1-12}
\multirow{2}{*}{$\pi_{0.5}$} & \cellcolor{paperTableSR}\textcolor{paperTableSRInk}{SR} & 40 & 20 & 0 & 20 & 10 & 20 & 0 & 10 & 0 & \cellcolor{paperTableSR!45}\textcolor{paperTableSRInk}{13.3} \\
 & \cellcolor{paperTableProgress}\textcolor{paperTableProgressInk}{Prog.} & 70.0 & 46.7 & 56.0 & 65.0 & 47.5 & 60.0 & 30.0 & 38.3 & 40.0 & \cellcolor{paperTableProgress!45}\textcolor{paperTableProgressInk}{50.4} \\
\midrule
\multirow{2}{*}{Wan base} & \cellcolor{paperTableSR}\textcolor{paperTableSRInk}{SR} & 70 & 50 & 50 & 70 & 30 & 40 & 10 & 20 & 20 & \cellcolor{paperTableSR!45}\textcolor{paperTableSRInk}{40.0} \\
 & \cellcolor{paperTableProgress}\textcolor{paperTableProgressInk}{Prog.} & 86.7 & 73.3 & 72.0 & 90.0 & 60.0 & 76.7 & 67.5 & 61.7 & 58.0 & \cellcolor{paperTableProgress!45}\textcolor{paperTableProgressInk}{71.8} \\
\cmidrule(lr){1-12}
\multirow{2}{*}{Action-free-2k} & \cellcolor{paperTableSR}\textcolor{paperTableSRInk}{SR} & \textbf{100} & 40 & 50 & 40 & 30 & 80 & 10 & 30 & 50 & \cellcolor{paperTableSR!45}\textcolor{paperTableSRInk}{47.8} \\
 & \cellcolor{paperTableProgress}\textcolor{paperTableProgressInk}{Prog.} & \textbf{100.0} & 60.0 & 76.0 & 77.5 & 60.0 & 91.7 & 67.5 & 60.0 & 76.0 & \cellcolor{paperTableProgress!45}\textcolor{paperTableProgressInk}{74.3} \\
\cmidrule(lr){1-12}
\multirow{2}{*}{Hand pose-2k} & \cellcolor{paperTableSR}\textcolor{paperTableSRInk}{SR} & \textbf{100} & 70 & 80 & 70 & 50 & 50 & 40 & 40 & 50 & \cellcolor{paperTableSR!45}\textcolor{paperTableSRInk}{61.1} \\
 & \cellcolor{paperTableProgress}\textcolor{paperTableProgressInk}{Prog.} & \textbf{100.0} & 80.0 & 92.0 & 82.5 & 75.0 & 80.0 & 75.0 & 83.3 & 74.0 & \cellcolor{paperTableProgress!45}\textcolor{paperTableProgressInk}{82.4} \\
\cmidrule(lr){1-12}
\multirow{2}{*}{Latent-action-2k} & \cellcolor{paperTableSR}\textcolor{paperTableSRInk}{SR} & \textbf{100} & \textbf{100} & \textbf{90} & 80 & \textbf{100} & 80 & 60 & 60 & 60 & \cellcolor{paperTableSR!45}\textcolor{paperTableSRInk}{81.1} \\
 & \cellcolor{paperTableProgress}\textcolor{paperTableProgressInk}{Prog.} & \textbf{100.0} & \textbf{100.0} & 96.0 & 95.0 & \textbf{100.0} & 91.7 & 85.0 & 88.3 & 74.0 & \cellcolor{paperTableProgress!45}\textcolor{paperTableProgressInk}{92.2} \\
\midrule
\multirow{2}{*}{\shortstack{Wan $p{=}0$\\action-only}} & \cellcolor{paperTableSR}\textcolor{paperTableSRInk}{SR} & 80 & 30 & 20 & 50 & 20 & 20 & 0 & 10 & 0 & \cellcolor{paperTableSR!45}\textcolor{paperTableSRInk}{25.6} \\
 & \cellcolor{paperTableProgress}\textcolor{paperTableProgressInk}{Prog.} & 90.0 & 60.0 & 60.0 & 77.5 & 57.5 & 55.0 & 57.5 & 41.7 & 48.0 & \cellcolor{paperTableProgress!45}\textcolor{paperTableProgressInk}{60.8} \\
\cmidrule(lr){1-12}
\multirow{2}{*}{\shortstack{Wan $p{=}0.5$\\joint}} & \cellcolor{paperTableSR}\textcolor{paperTableSRInk}{SR} & \textbf{100} & 60 & 60 & 40 & 30 & 30 & 10 & 0 & 20 & \cellcolor{paperTableSR!45}\textcolor{paperTableSRInk}{38.9} \\
 & \cellcolor{paperTableProgress}\textcolor{paperTableProgressInk}{Prog.} & \textbf{100.0} & 63.3 & 86.0 & 62.5 & 60.0 & 65.0 & 50.0 & 63.3 & 70.0 & \cellcolor{paperTableProgress!45}\textcolor{paperTableProgressInk}{68.9} \\
\cmidrule(lr){1-12}
\multirow{2}{*}{\shortstack{Wan $p{=}1$\\joint}} & \cellcolor{paperTableSR}\textcolor{paperTableSRInk}{SR} & 80 & 40 & 0 & 70 & 30 & 20 & 10 & 10 & 20 & \cellcolor{paperTableSR!45}\textcolor{paperTableSRInk}{31.1} \\
 & \cellcolor{paperTableProgress}\textcolor{paperTableProgressInk}{Prog.} & 90.0 & 60.0 & 54.0 & 80.0 & 62.5 & 68.3 & 55.0 & 60.0 & 56.0 & \cellcolor{paperTableProgress!45}\textcolor{paperTableProgressInk}{65.1} \\
\midrule
\multirow{2}{*}{\modelname{}-5k} & \cellcolor{paperTableSR}\textcolor{paperTableSRInk}{SR} & \textbf{100} & 90 & \textbf{90} & \textbf{90} & 90 & \textbf{90} & 70 & \textbf{90} & 70 & \cellcolor{paperTableSR!45}\textcolor{paperTableSRInk}{86.7} \\
 & \cellcolor{paperTableProgress}\textcolor{paperTableProgressInk}{Prog.} & \textbf{100.0} & 93.3 & \textbf{98.0} & \textbf{97.5} & 95.0 & \textbf{96.7} & 87.5 & \textbf{98.3} & 86.0 & \cellcolor{paperTableProgress!45}\textcolor{paperTableProgressInk}{94.7} \\
\cmidrule(lr){1-12}
\multirow{2}{*}{\modelname{}-10k} & \cellcolor{paperTableSR}\textcolor{paperTableSRInk}{SR} & \textbf{100} & 90 & \textbf{90} & \textbf{90} & \textbf{100} & \textbf{90} & \textbf{80} & \textbf{90} & \textbf{80} & \cellcolor{paperTableSR!45}\textcolor{paperTableSRInk}{\textbf{90.0}} \\
 & \cellcolor{paperTableProgress}\textcolor{paperTableProgressInk}{Prog.} & \textbf{100.0} & 93.3 & 96.0 & \textbf{97.5} & \textbf{100.0} & 93.3 & \textbf{95.0} & 95.0 & \textbf{94.0} & \cellcolor{paperTableProgress!45}\textcolor{paperTableProgressInk}{\textbf{96.0}} \\
\bottomrule
\end{tabular}}
\newsavebox{\appendixIDResultMeasure}
\setlength{\tabcolsep}{0pt}
\sbox{\appendixIDResultMeasure}{\appendixResultContent}
\setlength{\tabcolsep}{\dimexpr(\textwidth-\wd\appendixIDResultMeasure)/24\relax}
\ifdim\tabcolsep<0pt
  \PackageError{appendix results}{Table content exceeds text width}{Shorten headers before typesetting.}
\fi
\sbox{\appendixIDResultMeasure}{\appendixResultContent}
\typeout{Appendix ID results: width=\the\wd\appendixIDResultMeasure; height=\the\dimexpr\ht\appendixIDResultMeasure+\dp\appendixIDResultMeasure\relax; padding=\the\tabcolsep}
\makebox[\textwidth][c]{\usebox{\appendixIDResultMeasure}}\par
\paperTableReset
\endgroup
\end{table*}

\begin{table*}[tp]
\centering
\caption{\textbf{Complete L1 and L2 results (\%).} Each condition or task has ten trials ($N{=}60$ for L1 and $N{=}40$ for L2 per model). L1 conditions are position (clothes, chair), object (pillow, shoes), and background (PnP, rubbish) shifts. Averages weight conditions or tasks equally within each level. Bold indicates the best value for each metric in each column, including ties.}
\label{tab:progress_generalization}
\begingroup
\paperTableStyle
\newcommand{\appendixResultContent}{%
\begin{tabular}{*{14}{c}}
\toprule
 & & \multicolumn{7}{c}{\textbf{L1: seen-task generalization}} & \multicolumn{5}{c}{\textbf{L2: compositional generalization}} \\
\cmidrule(lr){3-9}\cmidrule(lr){10-14}
\rowcolor{paperTableHeader}
\textbf{Method} & \textbf{Metric} & \textbf{Clothes} & \textbf{Chair} & \textbf{Pillow} & \textbf{Shoes} & \textbf{PnP} & \textbf{Rubbish} & \textbf{Avg.} & \textbf{Chips} & \textbf{Clothes} & \textbf{Medicine} & \textbf{Bottle} & \textbf{Avg.} \\
\midrule
\multirow{2}{*}{Cosmos3} & \cellcolor{paperTableSR}\textcolor{paperTableSRInk}{SR} & 50 & 70 & 30 & 20 & 10 & 30 & \cellcolor{paperTableSR!45}\textcolor{paperTableSRInk}{35.0} & 0 & 0 & 10 & 0 & \cellcolor{paperTableSR!45}\textcolor{paperTableSRInk}{2.5} \\
 & \cellcolor{paperTableProgress}\textcolor{paperTableProgressInk}{Prog.} & 77.5 & 80.0 & 66.0 & 48.3 & 53.3 & 62.5 & \cellcolor{paperTableProgress!45}\textcolor{paperTableProgressInk}{64.6} & 36.7 & 40.0 & 28.3 & 16.7 & \cellcolor{paperTableProgress!45}\textcolor{paperTableProgressInk}{30.4} \\
\cmidrule(lr){1-14}
\multirow{2}{*}{DreamZero} & \cellcolor{paperTableSR}\textcolor{paperTableSRInk}{SR} & 40 & 50 & 10 & 10 & 10 & 20 & \cellcolor{paperTableSR!45}\textcolor{paperTableSRInk}{23.3} & 20 & 0 & 10 & 0 & \cellcolor{paperTableSR!45}\textcolor{paperTableSRInk}{7.5} \\
 & \cellcolor{paperTableProgress}\textcolor{paperTableProgressInk}{Prog.} & 70.0 & 70.0 & 58.0 & 55.0 & 26.7 & 50.0 & \cellcolor{paperTableProgress!45}\textcolor{paperTableProgressInk}{54.9} & 46.7 & 20.0 & 31.7 & 40.0 & \cellcolor{paperTableProgress!45}\textcolor{paperTableProgressInk}{34.6} \\
\cmidrule(lr){1-14}
\multirow{2}{*}{$\Psi_0$} & \cellcolor{paperTableSR}\textcolor{paperTableSRInk}{SR} & 40 & 40 & 10 & 50 & 10 & 20 & \cellcolor{paperTableSR!45}\textcolor{paperTableSRInk}{28.3} & 0 & 0 & 0 & 0 & \cellcolor{paperTableSR!45}\textcolor{paperTableSRInk}{0.0} \\
 & \cellcolor{paperTableProgress}\textcolor{paperTableProgressInk}{Prog.} & 75.0 & 63.3 & 54.0 & 75.0 & 46.7 & 60.0 & \cellcolor{paperTableProgress!45}\textcolor{paperTableProgressInk}{62.3} & 36.7 & 20.0 & 20.0 & 18.3 & \cellcolor{paperTableProgress!45}\textcolor{paperTableProgressInk}{23.8} \\
\cmidrule(lr){1-14}
\multirow{2}{*}{GR00T N1.7} & \cellcolor{paperTableSR}\textcolor{paperTableSRInk}{SR} & 40 & 30 & 30 & 20 & 10 & 20 & \cellcolor{paperTableSR!45}\textcolor{paperTableSRInk}{25.0} & 0 & 0 & 0 & 0 & \cellcolor{paperTableSR!45}\textcolor{paperTableSRInk}{0.0} \\
 & \cellcolor{paperTableProgress}\textcolor{paperTableProgressInk}{Prog.} & 72.5 & 66.7 & 70.0 & 63.3 & 46.7 & 60.0 & \cellcolor{paperTableProgress!45}\textcolor{paperTableProgressInk}{63.2} & 33.3 & 20.0 & 20.0 & 16.7 & \cellcolor{paperTableProgress!45}\textcolor{paperTableProgressInk}{22.5} \\
\midrule
\multirow{2}{*}{Wan base} & \cellcolor{paperTableSR}\textcolor{paperTableSRInk}{SR} & 30 & 50 & 20 & 20 & 10 & 0 & \cellcolor{paperTableSR!45}\textcolor{paperTableSRInk}{21.7} & 0 & 0 & 10 & 0 & \cellcolor{paperTableSR!45}\textcolor{paperTableSRInk}{2.5} \\
 & \cellcolor{paperTableProgress}\textcolor{paperTableProgressInk}{Prog.} & 72.5 & 70.0 & 56.0 & 60.0 & 60.0 & 50.0 & \cellcolor{paperTableProgress!45}\textcolor{paperTableProgressInk}{61.4} & 36.7 & 20.0 & 41.7 & 16.7 & \cellcolor{paperTableProgress!45}\textcolor{paperTableProgressInk}{28.8} \\
\cmidrule(lr){1-14}
\multirow{2}{*}{Action-free-2k} & \cellcolor{paperTableSR}\textcolor{paperTableSRInk}{SR} & 30 & 40 & 20 & 40 & 30 & 0 & \cellcolor{paperTableSR!45}\textcolor{paperTableSRInk}{26.7} & 10 & 0 & 10 & 0 & \cellcolor{paperTableSR!45}\textcolor{paperTableSRInk}{5.0} \\
 & \cellcolor{paperTableProgress}\textcolor{paperTableProgressInk}{Prog.} & 72.5 & 56.7 & 48.0 & 70.0 & 43.3 & 40.0 & \cellcolor{paperTableProgress!45}\textcolor{paperTableProgressInk}{55.1} & 43.3 & 36.0 & 36.7 & 26.7 & \cellcolor{paperTableProgress!45}\textcolor{paperTableProgressInk}{35.7} \\
\cmidrule(lr){1-14}
\multirow{2}{*}{Hand pose-2k} & \cellcolor{paperTableSR}\textcolor{paperTableSRInk}{SR} & 50 & 60 & 20 & 20 & 40 & 30 & \cellcolor{paperTableSR!45}\textcolor{paperTableSRInk}{36.7} & 50 & 20 & 20 & 0 & \cellcolor{paperTableSR!45}\textcolor{paperTableSRInk}{22.5} \\
 & \cellcolor{paperTableProgress}\textcolor{paperTableProgressInk}{Prog.} & 85.0 & 76.7 & 46.0 & 60.0 & 70.0 & 60.0 & \cellcolor{paperTableProgress!45}\textcolor{paperTableProgressInk}{66.3} & 70.0 & 48.0 & 55.0 & 50.0 & \cellcolor{paperTableProgress!45}\textcolor{paperTableProgressInk}{55.8} \\
\cmidrule(lr){1-14}
\multirow{2}{*}{Latent-action-2k} & \cellcolor{paperTableSR}\textcolor{paperTableSRInk}{SR} & 90 & \textbf{80} & 60 & 60 & 90 & 40 & \cellcolor{paperTableSR!45}\textcolor{paperTableSRInk}{70.0} & 80 & 50 & 60 & \textbf{60} & \cellcolor{paperTableSR!45}\textcolor{paperTableSRInk}{62.5} \\
 & \cellcolor{paperTableProgress}\textcolor{paperTableProgressInk}{Prog.} & 95.0 & 86.7 & 88.0 & 80.0 & 93.3 & 70.0 & \cellcolor{paperTableProgress!45}\textcolor{paperTableProgressInk}{85.5} & 90.0 & 68.0 & 80.0 & 76.7 & \cellcolor{paperTableProgress!45}\textcolor{paperTableProgressInk}{78.7} \\
\midrule
\multirow{2}{*}{\modelname{}-5k} & \cellcolor{paperTableSR}\textcolor{paperTableSRInk}{SR} & 80 & \textbf{80} & 50 & 80 & \textbf{100} & 50 & \cellcolor{paperTableSR!45}\textcolor{paperTableSRInk}{73.3} & 80 & \textbf{60} & 70 & 50 & \cellcolor{paperTableSR!45}\textcolor{paperTableSRInk}{65.0} \\
 & \cellcolor{paperTableProgress}\textcolor{paperTableProgressInk}{Prog.} & 95.0 & \textbf{90.0} & 86.0 & 90.0 & \textbf{100.0} & 75.0 & \cellcolor{paperTableProgress!45}\textcolor{paperTableProgressInk}{89.3} & 93.3 & \textbf{70.0} & 85.0 & \textbf{83.3} & \cellcolor{paperTableProgress!45}\textcolor{paperTableProgressInk}{82.9} \\
\cmidrule(lr){1-14}
\multirow{2}{*}{\modelname{}-10k} & \cellcolor{paperTableSR}\textcolor{paperTableSRInk}{SR} & \textbf{100} & \textbf{80} & \textbf{80} & \textbf{90} & \textbf{100} & \textbf{70} & \cellcolor{paperTableSR!45}\textcolor{paperTableSRInk}{\textbf{86.7}} & \textbf{90} & \textbf{60} & \textbf{80} & \textbf{60} & \cellcolor{paperTableSR!45}\textcolor{paperTableSRInk}{\textbf{72.5}} \\
 & \cellcolor{paperTableProgress}\textcolor{paperTableProgressInk}{Prog.} & \textbf{100.0} & \textbf{90.0} & \textbf{92.0} & \textbf{96.7} & \textbf{100.0} & \textbf{85.0} & \cellcolor{paperTableProgress!45}\textcolor{paperTableProgressInk}{\textbf{93.9}} & \textbf{96.7} & \textbf{70.0} & \textbf{90.0} & 81.7 & \cellcolor{paperTableProgress!45}\textcolor{paperTableProgressInk}{\textbf{84.6}} \\
\bottomrule
\end{tabular}}
\newsavebox{\appendixGenResultMeasure}
\setlength{\tabcolsep}{0pt}
\sbox{\appendixGenResultMeasure}{\appendixResultContent}
\setlength{\tabcolsep}{\dimexpr(\textwidth-\wd\appendixGenResultMeasure)/28\relax}
\ifdim\tabcolsep<0pt
  \PackageError{appendix results}{Table content exceeds text width}{Shorten headers before typesetting.}
\fi
\sbox{\appendixGenResultMeasure}{\appendixResultContent}
\typeout{Appendix L1-L2 results: width=\the\wd\appendixGenResultMeasure; height=\the\dimexpr\ht\appendixGenResultMeasure+\dp\appendixGenResultMeasure\relax; padding=\the\tabcolsep}
\makebox[\textwidth][c]{\usebox{\appendixGenResultMeasure}}\par
\paperTableReset
\endgroup
\end{table*}

\etocdepthtag.toc{main}
\hypersetup{pdfview=XYZ}

\end{document}